\documentclass[11pt]{article}
\usepackage[letterpaper,margin=1in]{geometry}
\usepackage{times}
\usepackage{xcolor}
\usepackage{fixthmtools}
\usepackage{subcaption}

\usepackage[authoryear,citations,centerfigures,commands,enumerate,environments,theorems]{AVT}
\newcommand{\redeclaretheorem}[2]{\expandafter\let\csname #1\endcsname\undefined\expandafter\let\csname end#1\endcsname\undefined\expandafter\let\csname c@#1\endcsname\undefined\declaretheorem[style=#2]{#1}}
\redeclaretheorem{lemma}{plain}\redeclaretheorem{proposition}{plain}\redeclaretheorem{corollary}{plain}
\redeclaretheorem{assumption}{plain}\redeclaretheorem{conjecture}{plain}\redeclaretheorem{definition}{plain}\redeclaretheorem{example}{plain}
\redeclaretheorem{remark}{definition}
\makeatletter
\newcommand{\twocol@do}{\if@twocolumn\expandafter\@firstoftwo\else\expandafter\@secondoftwo\fi}
\def\twocol@opt#1{\@ifnextchar[{\twocol@opt@i{#1}}{\twocol@opt@i{#1}[]}}
\def\twocol@opt@i#1[#2]{\@ifnextchar[{\twocol@opt@ii{#1}{#2}}{\twocol@opt@ii{#1}{#2}[]}}
\def\twocol@opt@ii#1#2[#3]{\twocol@do{#1#3}{#2}}
\newcommand{\twocolbreak}{\@ifstar{\twocol@opt{\notag\\&}}{\twocol@opt{\\}}}
\newcommand{\amp}{&}
\def\*[#1\*]{\in@{&}{#1}\ifin@\begin{align*}#1\end{align*}\else\in@{\\}{#1}\ifin@\begin{gather*}#1\end{gather*}\else\begin{equation*}#1\end{equation*}\fi\fi}
\makeatother

\DeclareMathOperator{\polylog}{polylog}
\DeclareMathOperator{\poly}{poly}

\usepackage[capitalize]{cleveref}
\usepackage{crossreftools}
\expandafter\csname g@addto@macro\endcsname{\appendix}{\crefalias{section}{appendix}}

\newcommand{\one}{\mathbf{1}}

\let\pair\relax
\RegisterPairedDelimiter[2]{\pair}{\innerproddelim}

\usepackage{booktabs}

\usepackage[normalem]{ulem}
\newcommand{\rmv}[1]{{\color{red}\sout{#1}}}              %
\newcommand{\rmvblock}[1]{{\color{red}[\textbf{removed:} #1]}} %
\ifdefined\acceptchanges
  
  \renewcommand{\rmv}[1]{}
  \renewcommand{\rmvblock}[1]{}
\fi

\newcommand{\papertitle}{Anisotropic Gaussian Follow-the-Perturbed-Leader for Structured Online Learning}
\newcommand{\paperkeywords}{follow-the-perturbed-leader, online learning, structured online learning}

\title{\papertitle}
\author{Jeffrey Negrea\\ \small University of Waterloo and the Vector Institute \and Alexander Terenin\\ \small Cornell University \and Gabriele Farina\\ \small MIT}
\date{}
\newcommand{\acks}[1]{\section*{Acknowledgments}#1}

\begin{document}

\maketitle

\begin{abstract}
In online learning with a finite set of actions in $\mathbb{R}^d$ and linear rewards, follow-the-perturbed-leader (FTPL) is oracle-efficient, requiring a single linear optimisation per round, but its regret is well understood mainly when the perturbations are independent across coordinates.
We present a regret bound for Gaussian FTPL with an arbitrary covariance, in terms of a novel measure of the mutual compatibility of the covariance and the action and reward sets.
Using our bound, we show that for maximum matchings of the complete graph on $2m+1$ vertices with rewards determined predominantly by vertex values, anisotropic FTPL achieves the minimax regret rate $\Theta(\sqrt{T\log m})$, while IID Gaussian FTPL with any predetermined sequence of variances has worst-case regret $\Omega(\sqrt{T m \sqrt{ \log m}})$.
For IID Gaussian perturbations, our bound recovers the best known FTPL rates for structured online learning with general action sets and, because it accounts for how well separated the actions are, gives sharper rates in some cases. 
In particular, for binary action sets in which every action has the same number of ones and any rewards taking values in $[0,1]$ on every action, IID Gaussian FTPL achieves minimax rates up to log factors when the actions are sufficiently separated, including for random action sets of moderate size, and for any such action set after a suitable (though non-constructive) change of representation.

\end{abstract}

\par\medskip\noindent\textbf{Keywords:} \paperkeywords

\section{Introduction}\label{sec:intro}
In many online learning games, including online learning for shortest paths, matchings, subsets of a given size, etc., the learner's actions may be represented as a set of vectors in a low-dimensional space where rewards are representable by linear functions. 
Many such problems are captured by the structured online learning setting studied by \textcite{koolen10} and others. 
In problems with exponentially large action sets for the learner, maintaining and sampling from an explicit probability distribution on actions can be computationally prohibitive. 
This motivates oracle-efficient online learning, where the learner has access to specific methods (in our case, a linear optimisation oracle), and one favours algorithms that are efficient with respect to the number of oracle calls and elementary operations. 
We investigate an oracle-efficient learning algorithm, anisotropic Gaussian linear follow-the-perturbed-leader (FTPL) on a slight generalisation of structured online learning. 
We provide a broader picture of the related work for such online learning problems in \cref{sec:related-work}.

Let $\c V\subset\R^d$ be a finite set, representing the action set of an online learning agent (the learner); and let $\c Y\subset\R^d$ with $\pair{y}{v}$ bounded uniformly over $y\in \c Y$ and $v\in\c V$ be the set of reward vectors that may be chosen by the learner's adversary. 
At each round $t\in\{1,\dots,T\}$ the learner selects a probability distribution on $\c V$, $p_t$, based on the history (the history being the learner's past actions, $x_s\in\c V$, and the past rewards chosen by the adversary, $y_s\in \c Y$, for $s<t$); then the adversary selects $y_t\in\c Y$ based on the history and the distribution $p_t$; then an action $x_t$ is sampled according to $p_t$.
The learner receives reward $\pair{x_t}{y_t}$ for round $t$.
The learner's performance is measured by their expected regret up to round $T$, defined by: 
\*[
    R_T = \E\sbr{\max_{x\in\c V} \del{\sum_{t=1}^T \pair{x}{y_t}} -\sum_{t=1}^T \pair{x_t}{y_t}}.
\*]
The learner aims to minimise $R_T$ in the worst case over $y_1,\dots, y_T$.
The structured online learning setting, studied by \textcite{koolen10,cohen2015following}, is when $\c V\subseteq \{0,1\}^d$ and $\c Y = [0,1]^d$.

\emph{Gaussian linear follow-the-perturbed-leader} (FTPL) is a policy for the learner in the above game under which the learner's action is sampled according to:
\*[
    x_t =\argmax_{x\in\c V}\pair{x}{g_{t-1}+z_t},
\*]
where $g_{t-1} = \sum_{s=1}^{t-1} y_s$ is the cumulative past reward, and $z_t \sim N_d(0,\Sigma)$ are independent and identically distributed (IID) Gaussian random variables with (positive semidefinite) covariance matrix $\Sigma\in\R^{d\times d}$, such that $z_t\indep (x_1,\dots,x_{t-1},y_1,\dots, y_t)$.
This policy involves sampling one Gaussian random vector with known covariance and one linear optimisation on $\c V$ per round. Thus, it admits an oracle-efficient implementation given a linear optimisation oracle for $\c V$. 
The probability distribution $p_t$ that the learner selects on each round is defined implicitly as the conditional law of $x_t$ given the history.
Gaussian FTPL with \emph{isotropic} perturbations, meaning $\Sigma = \sigma^2 I$ for some $\sigma>0$, was studied by \textcite{cohen2015following}  for structured online learning. The present work analyses Gaussian FTPL with \emph{anisotropic} perturbations (meaning $\Sigma$ may not be isotropic) for general finite $\c V\subset \R^d$ and $\c Y\subset\R^d$ with $\pair{y}{v}$ uniformly bounded for $y\in \c Y$ and $v\in\c V$. 

For general $\c V\subseteq \{0,1\}^d$ \textcite{cohen2015following} show that isotropic Gaussian FTPL has $R_T \leq O(\sqrt{Tm^2\log\abs{\c V}})$, where $m = \max\{\norm{v}_1 : v\in\c V\}$. They also show (i) for $\c V = \mathrm{MSet}(d,m) = \{v\in\{0,1\}^d : \norm{v}_1=m\}$, which corresponds to selection of a subset of $m$ out of $d$ indices, $R_T \leq O(\sqrt{Tm\log\abs{\c V}})$, which is the minimax rate for that instance; and (ii) there are some action sets where FTPL with perturbations that are IID across coordinates (from any distribution among a large class of log-concave distributions including Gaussians) is not minimax optimal. On their example IID Gaussian FTPL has regret $\Omega(d^{5/4}\sqrt T)$, while the algorithm of \textcite{koolen10} achieves $O(d\sqrt T)$. Their lower bound only applies to IID perturbations and they conjecture that FTPL with non-IID perturbations may achieve optimal regret.

The primary research questions we address are:
\begin{enumerate}
    \item Can one develop a tractable extension of the regret bound of \textcite{cohen2015following} that holds in the anisotropic case, for general reward classes $\c Y$, and for general finite action sets?
    \item Are there settings where anisotropic Gaussian FTPL is strictly superior to isotropic Gaussian FTPL?
\end{enumerate}
We answer both in the affirmative. 
First, in \cref{thm:main-result-general-form} we bound the regret of anisotropic Gaussian linear FTPL in terms of a novel measure of the mutual compatibility of $\c V, \c Y$ and $\Sigma$ (generalising an analogous quantity in \cite{terenin2025adversarial}), and the expected maximum of the perturbations evaluated on the action set.
This bound is informative even when $\Sigma$ is isotropic. For $\c V\subseteq \{0,1\}^d$ the bound of \textcite{cohen2015following} depends on the problem only through $\abs{\c V}$ and $m$, whereas our measure of mutual compatibility quantifies how the rewards in $\c Y$ separate the actions in $\c V$. For isotropic FTPL on $\c V\subseteq\{0,1\}^d$, this improves on their bound by a factor of $\sqrt m$ when payoffs are bounded as in \cref{subsec:farina-general}, and by a factor of $m$ when, in addition, no two actions have many coordinates with value $1$ in common (\cref{cor:random-action-sets}).

Second, in \cref{sec:odd-matchings} we construct a family of examples (a sequence of $\c V$ and $\c Y$) indexed by a size $m$ where anisotropic Gaussian FTPL achieves the minimax rate of $\Theta(\sqrt{T\log m})$, while isotropic FTPL with any predetermined scaling schedule (essentially, allowing non-constant learning rates) has worst-case regret $\Omega(\sqrt{Tm\sqrt{\log m}})$. 
This provides indirect evidence in support of the conjecture from \textcite{cohen2015following}, but does not resolve it; they consider rewards in $[0,1]^d$, which differs from our example, and we do not obtain the $O(d\sqrt T)$ rate on their lower-bound instance.
FTPL with dependent perturbations has also been analysed via separation conditions on the perturbation \cite{dudik2020oracle,block2025small} (see \cref{sec:related-work} for further details). On the instance in \cref{sec:odd-matchings} our results improve over the worst-case guarantees of the best tuned versions of either of these bounds by a $\mathrm{poly}(m)$ factor (\cref{apdx:separation-bounds}).

\section{Regret bound}
The following bounds the regret of anisotropic Gaussian linear FTPL in the setting of \cref{sec:intro}.
\begin{restatable}{theorem}{ThmMainResult}
\label{thm:main-result-general-form}
    Suppose $\c{V}\subset \R^d$ is finite and $\c Y\subset \R^d$ such that $\pair{v}{y}$ is bounded for $y\in\c{Y}, v\in\c{V}$. Suppose $\Sigma\in\R^{d\times d}$ is symmetric positive semidefinite. 
    Let
    \*[
    L_{\c Y,\c V,\Sigma} ={} & \inf_{\theta\colon\c Y \to \R}\inf\Big\{\lambda\ge0 \ :\ 
    \del{\forall y\in\c Y,\ x,v\in\c V}
    \twocolbreak*[][] \sbr{(\pair{y}{x}-\theta(y))\pair{y}{x-v}\ \le\ \lambda\pair{\Sigma x}{x-v}} \Big\}.
    \*]
    Then, for $z\sim N_d(0,\Sigma)$, the expected regret of Gaussian linear FTPL with covariance $\Sigma$ is bounded as:
    \*[
        R_T \leq\E\sbr[2]{\max_{v\in\c{V}}\pair{z}{v}}+ \frac{1}{2} T  L_{\c{Y}, \c{V}, \Sigma} \E\sbr[2]{\max_{v\in \c{V}} \abs{\pair{z}{v}}},
    \*]        
    where the right-hand side is $+\infty$ if $L_{\c{Y},\c{V},\Sigma}=+\infty$, even if the expected maximum is $0$.
    Furthermore, if $\infty>\bar L \geq L_{\c{Y},\c{V},\Sigma_1}$, $\Sigma =  \frac{1}{2} T \bar L\Sigma_1$, and $w\sim N_d(0,\Sigma_1)$ we have:
    \[\label{eq:main-result-tuned-bound}
        R_T \leq \sqrt{2T \bar L}\E\sbr[2]{\max_{v\in\c{V}}\abs{\pair{w}{v}}}.
    \]    
\end{restatable}
\cref{sec:body-proofs} outlines the proof, with details in \cref{apdx:proofs}.
In the applications, we use the form in \cref{eq:main-result-tuned-bound} as it has been tuned to be the tightest possible among the scale family of covariances given by some shaping choice $\Sigma_1$ for a given upper bound $\bar L$ on $L_{\c{Y},\c{V},\Sigma_1}$, after applying the relaxation $\E\max_{v}{\pair{z}{v}}\leq \E\max_{v}\abs{\pair{z}{v}}$.
Note that $\sqrt{L_{\c{Y},\c{V},\Sigma_1}}\E\sbr[0]{\max_{v\in\c{V}}\abs{\pair{w}{v}}}$, for $w\sim N_d(0,\Sigma_1)$, is invariant to rescaling $\Sigma_1$.
The bound is only non-vacuous under certain structural conditions relating $\c{Y},\c{V}$ and $\Sigma$ or $\Sigma_1$ that we describe below.
Applying this bound for a given covariance shape $\Sigma_1$ requires two computations. First, one must establish an upper bound on $L_{\c{Y},\c{V},\Sigma_1}$, $\bar L$. Second, one must bound the Gaussian maximum.

\paragraph{$\Sigma$ should distinguish the actions that $\c Y$ distinguishes.}
We say that $\Sigma$ \emph{distinguishes the actions that $\c Y$ distinguishes} if, for all $x,v\in\c V$, $\Sigma(x-v)=0$ implies $\pair{y}{x-v}=0$ for every $y\in\c Y$. If this fails for a pair $x,v$, then $\pair{z}{x}=\pair{z}{v}$ almost surely, so FTPL cannot randomise, and thus behaves like follow-the-leader, between them. In that case $L_{\c Y,\c V,\Sigma}=+\infty$, since adding the constraints for $(x,v)$ and $(v,x)$ shows that there are no feasible $\lambda<\infty$ (the sum constraint is $\pair{y}{x-v}^2\le \lambda\cdot 0$). Thus the bound in \cref{thm:main-result-general-form} is only non-vacuous if $\Sigma$ distinguishes the actions that $\c Y$ distinguishes.
A sufficient condition is that $\c Y\subset \mathrm{col}(\Sigma)$.

\paragraph{$(\c V,\Sigma)$ should satisfy a normal-cone condition.}
If $\pair{x_2}{\Sigma x_1} \leq \pair{x_1}{\Sigma x_1}$ for all $x_1,x_2\in\c{V}$ then we say $(\c V,\Sigma)$ satisfy the \emph{normal-cone condition} (NCC). The NCC is equivalent to (a) $\Sigma x_1$ lying in the normal cone of $\mathrm{conv}(\c V)$ at $x_1$, for every $x_1$; and to (b) $\Var\pair{z}{x_1}\ge\Cov(\pair{z}{x_1},\pair{z}{x_2})$ for all $x_1,x_2\in\c V$ and $z\sim N_d(0,\Sigma)$.
The NCC acts as a self-consistency requirement of the perturbation distribution. For $z\sim N(0,\Sigma)$, $\E[z\given\pair{z}{x_1}=s]=s\Sigma x_1/\pair{\Sigma x_1}{x_1}$. Thus, up to rescaling, $\Sigma x_1$ is the \emph{conditional mean perturbation function given that $x_1$ received a positive perturbation}. The NCC says that each $x_1\in\c V$ is a best response to its own conditional mean perturbation. 
If (i) the NCC fails, (ii) for all $x_1,x_2\in\c V$ there is a $y\in \c Y$ with $\pair{x_1}{y}=\pair{x_2}{y}$, and (iii) $\exists v_1,v_2\in\c V$ and $y\in \c Y$ such that $\pair{v_1}{y}\neq \pair{v_2}{y}$ then $L_{\c{Y},\c{V},\Sigma} = +\infty$. For most $\c V$ and $\c Y$ of interest (ii) and (iii) hold, and in that case the bound is only non-vacuous under the NCC.
Sufficient conditions for the NCC to hold when $\c V\subseteq\{0,1\}^d$ include diagonal $\Sigma$; $\Sigma$ with non-positive off-diagonals and diagonally dominant rows; equicorrelated $\Sigma$ with $\rho\in[0,1)$ on equicardinal $\c V$; and block-diagonal combinations of these for product action sets. One example where the NCC fails is when a low-variance action is positively correlated with a high-variance action (nested supports of binary vectors being the simplest case in which this arises).

\paragraph{Bounding $L_{\c{Y},\c{V},\Sigma_1}$.}
We interpret $L_{\c{Y},\c{V},\Sigma_1}$ as a measure of the mutual compatibility of the reward set, action set, and covariance matrix (with smaller values indicating better compatibility). It quantifies, simultaneously, (a) how effectively $\Sigma_1$ distinguishes the actions that $\c Y$ distinguishes (by comparing $\pair{y}{x-v}$ and $\pair{\Sigma_1 x}{x-v}$), and (b) how appropriate $\Sigma_1$ is for the action set (in terms of how much margin there is in the NCC).
We bound $L_{\c{Y},\c{V},\Sigma_1}$ on a case-by-case basis in our applications. 
For each $y\in \c Y$, $\theta(y)$ represents a shift of the rewards of all of the actions by the same amount, replacing $\c Y$ with its quotient under translation by a constant function.  
Typically, we find that setting $\theta(y)=0$ is sufficient to achieve an acceptable bound, at least in settings where $\c Y$ does not contain rewards with materially different constant shifts.

\paragraph{Bounding the Gaussian max.}
The Gaussian maxima in the bound measure the complexity of the action set relative to the geometry of the covariance $\Sigma$.
By the Gaussian maximal inequality, $\E\sbr[0]{\max_{v\in\c{V}}\abs{\pair{w}{v}}} \leq \sqrt{2\bar\sigma^2\log(2\abs{\c V}) }$ for $\bar\sigma^2 = \max_{v\in\c{V}}\E\sbr[0]{\pair{w}{v}^2}$. Applying this relaxation:
\*[
    R_T\le 2\sqrt{T\,L_{\c{Y},\c{V},\Sigma_1}\,\bar\sigma^2\,\log(2\abs{\c{V}})}.
\*]
However, this inequality is not always tight enough, as we see in \cref{sec:odd-matchings}. Looseness occurs, for example, when many actions receive highly correlated perturbations, so that $\abs{\c V}$ overcounts the effective number of terms in the max.

\section{Applications}\label{sec:applications}
We apply \cref{thm:main-result-general-form} in a variety of settings. With one exception (\cref{subsec:koolen-general} in the case $\c V = \mathrm{MSet}(d,m)$, where \textcite{cohen2015following} obtain a bound smaller by a factor $\sqrt m$) our bounds match or improve on prior FTPL results.

\subsection{Rewards in $[0,1]^d$, actions in $\c V\subseteq\{0,1\}^d$}
\label{subsec:koolen-general}
In the setting studied by \textcite{koolen10,cohen2015following}, the action set is $\c{V} \subseteq \{0,1\}^d$, with $m = \max\{\norm{v}_1 \ :\ v\in\c V\}$, and the reward set $\c{Y}= [0,1]^d$ is \emph{coordinate-bounded} (each entry of $y$ is in $[0,1]$). 
Applying \cref{thm:main-result-general-form} with $\Sigma_1=I$ gives $L_{[0,1]^d,\c{V}, I}\le m$. Thus, for $\Sigma = \tfrac12 m T I$, and $w\sim N_d(0,I)$,
\*[
R_T \;\le\; \sqrt{2 T m}\,\E\sbr{\max_{v\in\c V}\abs{\pair{v}{w}}}\;\le\; 2\sqrt{Tm^2\log(2\abs{\c V})},
\*]
matching the rate of \textcite{cohen2015following} for general $\c V\subseteq\{0,1\}^d$, the best FTPL bound we are aware of. The derivation, comparison to \textcite{cohen2015following}'s tighter $O(\sqrt{Tm\log\abs{\c V}})$ bound for $\c V=\mathrm{MSet}(d,m)$, and a discussion of why anisotropy on $\Sigma_1$ does not improve this bound for permutation-invariant $\c V$ are in \cref{apdx:koolen-general-derivation}.

\subsection{Rewards in a rectangle, actions in $\c V\subseteq\{0,1\}^d$}
\label{subsec:koolen-rectangle}
Let $\c{Y}= \bigtimes_{i=1}^d [0,s_i]$ where $s_i>0$ for $i\leq d$, and $\c{V} \subseteq \{0,1\}^d$.
Let $s_{(d-i)}$ denote the $(i+1)$th largest element of $s_{1:d}$ and define $\lambda_{s,m}=\sum_{i=0}^{m-1}s_{(d-i)}$. Applying \cref{thm:main-result-general-form} with $\Sigma_1=\mathrm{diag}(s_i:i\in\{1,\dots,d\})$ gives $L_{\c Y,\c V,\Sigma_1}\le\lambda_{s,m}$. Thus, for $\Sigma = \tfrac12\lambda_{s,m}T\Sigma_1$ and $w\sim N_d(0,\Sigma_1)$,
\*[
R_T 
    & \;\le\; \sqrt{2T\lambda_{s,m}}\,\E\sbr{\max_{v\in\c V}\abs{\pair{v}{w}}} 
    \twocolbreak* \;\le\; 2\lambda_{s,m}\sqrt{T\log(2\abs{\c V})},
\*]
since $\Var\pair{v}{w}=\sum_{i=1}^dv_is_i\le\lambda_{s,m}$ for all $v$. As a comparison, \cref{thm:main-result-general-form} with $\Sigma_1=I$ on the same $\c Y$ gives $L_{\c Y,\c V,I}\le s_{\max}\lambda_{s,m}$, where $s_{\max}=\max_{i\leq d} s_i$, so the bound applied to isotropic FTPL yields $R_T\le 2\sqrt{m\,s_{\max}\lambda_{s,m}T\log(2\abs{\c V})}$. The anisotropic bound is smaller by a factor of $\sqrt{m s_{\max}/\lambda_{s,m}}\in[1,\sqrt m]$. This can be $\Theta(\sqrt m)$ when one coordinate's loss range dominates the sum of the next $m-1$. The details are in \cref{apdx:koolen-rectangle-derivation}.

\subsection{Payoff-bounded rewards, actions in $\c V\subseteq\{0,1\}^d$}\label{subsec:farina-general}

Suppose $\c{V} \subseteq \{0,1\}^d$, $m = \max\{\norm{v}_1 \ :\ v\in\c V\}$, and the reward set is \emph{payoff-bounded}, $\c{Y}= \cbr{y\in[0,1]^d \ :\ \pair{y}{v}\leq 1\;\forall v\in\c V}$, a strictly tighter constraint on the adversary than coordinate-boundedness alone. This instantiation is natural in games, as it corresponds to bounding the \emph{payoffs} (realised rewards in the game) rather than the coordinates of the reward vectors (\emph{cf.} \textcite{farina2022kernelized}). Applying \cref{thm:main-result-general-form} with $\Sigma_1=I$ gives $L_{\c Y,\c V,I}\le 1$ and, with $\Sigma=\tfrac12 TI$ and $w\sim N_d(0,I)$,
\*[
R_T \;\le\; \sqrt{2T}\,\E\sbr{\max_{v\in\c V}\abs{\pair{v}{w}}}\;\le\; 2\sqrt{Tm\log(2\abs{\c V})}.
\*]
The closest published FTPL bound, in \textcite{cohen2015following}, is for the coordinate-bounded case and is $O(m\sqrt{T\log\abs{\c V}})$. Derivation, comparison to the minimax rate, and further discussion are in \cref{apdx:farina-general-derivation}.

\subsection{Odd matchings with vertex-driven rewards}\label{sec:odd-matchings}
Let $m\geq 2$ and let $n=2m+1$. 
Let $K_n$ denote the complete graph on $n$ vertices. 
$K_n$ has precisely $d = \binom{n}{2}$ edges.
Denote the edges of $K_n$ by $E_n = \{e_1, \ldots, e_d\}$.
We consider the decision set $\c V$ given by the set of matchings of size $m$ in $K_n$.
It is straightforward to verify that $\abs{\c V} = n!!$, so $\log \abs{\c V}  \in \Theta(m \log m)$.
A decision is represented by a binary vector $v\in \{0,1\}^d$ with $\norm{v}_1 = m$, where the $e$th coordinate of $v$ is $1$ if the $e$th edge of $K_n$ is in the matching and $0$ otherwise.
Payoffs are assigned to matchings according to a value associated with each edge, so that for a payoff vector $y\in [0,s]^d$ for some $s>0$, the payoff of the matching $v\in \c V$ is $\pair{y}{v}$.

FTPL on this $\c V$ runs in $\mathrm{poly}(m)$ time, via the blossom algorithm of \textcite{edmonds1965paths}. Exponential weights' normalisation is $\#P$-hard in general (by reduction from the permanent \cite{valiant1979complexity}). Whether there is a polynomial-time algorithm for approximately sampling from the exponential weights distribution on this decision set with edge weights as below is not established, to our knowledge. FTRL and OMD over the matching polytope are poly-time but less efficient than FTPL.

Consider the case where the payoffs attributed to edges are largely, but not perfectly, attributable to a value associated with its vertices. That is, for edge $e = \{i,j\}$, the payoff $y_e$ is given by $y_e = u_i + u_j + r_e$, where $u_i$ is a value associated with vertex $i$ and $r_e$ is a small edge-level deviation term. In this case, the payoffs are not isotropic; edges with a common vertex share a common contribution in their payoffs.
We assume that $u_i\in [0,1]$ for all $i\in \{1,\dots,n\}$, and that $r_e \in [0,\epsilon]$ for all $e\in E_n$, for some small $\epsilon > 0$. 
For $\epsilon$ sufficiently small, this game is essentially equivalent to prediction-with-expert-advice where the experts correspond to which vertex to leave out of the matching. For $\epsilon\in\Theta(1/m)$, the actual edge choices are as important as which vertex is left out. For $\epsilon$ very large, the edge-level payoffs matter the most. We will focus on the very small $\epsilon$ regime, where the payoffs are essentially determined by the vertex-level values, as we can establish that the minimax rate in this case is much smaller than isotropic FTPL can achieve. 

The ``natural'' class of anisotropic covariances for this problem are $\Lambda(a,b) = a^2 W W^T+b^2 I$, where $W\in \R^{d\times n}$ is the edge-vertex incidence matrix of $K_n$ ($W_{e,i} = 1$ if edge $e$ is incident to vertex $i$, and $0$ otherwise). The proof of the following result is in \cref{apx:odd-matching-proof}.

\begin{restatable}{theorem}{ThmOddMatching}
    \label{thm:matchings-theorem}
    Let $\c V$ be the edge inclusion vectors for odd matchings of a complete graph on $n=2m+1$ vertices, $W$ the edge-vertex incidence matrix, and $\c Y = \{Wu+r\ :\ u\in[0,1]^n,\ r\in[0,\epsilon]^d\}$. If $0<\epsilon\leq m^{-2}$, then
    \begin{enumerate}
        \item For $T\geq \log(2m+1)$ the minimax expected regret is $\Theta(\sqrt{T \log m})$.
        \item Anisotropic Gaussian linear FTPL with $\Sigma = \frac{1}{2} T ( 1+\epsilon m)\Lambda(1,\sqrt{\epsilon})$ has $R_T \leq 6 \sqrt{T \log (4m+2)}$.
        \item If $T\geq  125 \frac{\sqrt{\log m}}{\epsilon^2 m}$ then for any predetermined sequence of variances, $\sigma_1^2,\dots,\sigma_T^2$, (isotropic) Gaussian linear FTPL using covariance matrix $\sigma_t^2 I$ at time $t$ has $R_T \geq \frac{1}{11}\sqrt{T m \sqrt{\log m}}$ on some instance.
    \end{enumerate}
\end{restatable}
In principle, for this example one could develop a bespoke two-level Hedge-over-IID-FTPL that aggregates over the omitted vertex, running FTPL to select a matching on the resulting subgraph. This requires $2m+1$ oracle calls per round and achieves the minimax rate because, within each subgame, only the residuals vary. While technically efficient, this is less efficient than the one oracle call anisotropic FTPL requires. Further, we hypothesise that in general problems with structured reward classes, one could develop an adaptive FTPL algorithm to learn the appropriate covariance matrix, like an FTPL version of Full-Matrix AdaGrad. Such a method may not need to know the reward class structure in advance, while bespoke two-level algorithms would.

\subsection{Random embeddings and random action sets}\label{subsection:random-embedding-bounded-response}
For reward vectors with payoffs bounded in $[0,1]$, a superset of the reward class in \cref{subsec:farina-general}, we show that a modified representation of the problem always exists for which the FTPL regret bound is lower by a factor of $\sqrt{m}$ than the bounds from \cref{subsec:farina-general}, with the alternative representation at most $O(m\log(ed/m))$ higher-dimensional. For convenience, we assume actions in $\c V$ have balanced support (by padding any $\c V\subseteq\{0,1\}^d$ with $m$ extra coordinates if needed; details in \cref{apdx:overlap}).

\begin{restatable}{proposition}{ThmRandomEmbedding}\label{thm:random-embedding}
    Suppose $\c{V}\subseteq \mathrm{MSet}(d,m)$ and $\c{Y}= \cbr{y\in\R^d \ :\ 0\le\pair{y}{v}\le 1\ \forall v\in\c{V}}$.
    For integer $k\ge 2+ 8\log(\frac{ed}{m})$ there exists 
    $\phi : \c{V} \to \mathrm{MSet}(d+2mk,m(k+1))$
    injective with $\pair{\phi(v)}{\psi(y)} = \pair{v}{y}$ for all $v\in\c V ,y\in \c Y$, where $\psi : \c Y \to \R^{d+2mk}$ is given by $\psi(y)=(y,0)$, such that 
    Gaussian FTPL on $\phi(\c V)$ against $\psi(\c Y)$ with $\Sigma={\tfrac{4}{(k+1)m}TI}$ has $R_T \leq {4\sqrt{2T\log(2\abs{\c V})}}$.
\end{restatable}
The games on $(\c V,\c Y)$ and on $(\phi(\c V),\psi(\c Y))$ have the same payoffs, so a learner who uses FTPL on $\phi(\c V)$ to play $\phi^{-1}$ of its output on $\c V$ satisfies the same bound.
Since the existence of $\phi$ is shown non-constructively, this does not have immediate practical consequences for efficient learning; however it does suggest that FTPL's performance guarantees can be improved merely by better choice of representation, and finding such representations may be useful in practice.

For the symmetric class $\cbr{y:\abs{\pair{y}{v}}\le1\ \forall v\in\c V}$, the shift $y\mapsto y+\frac1m\1$, where $\1$ is the vector with $1$ in every coordinate, adds $1$ to every payoff, which changes neither the learner's actions nor the regret, and maps the class into $2\c Y=\cbr{2y : y\in\c Y}$; the same argument then gives $R_T\le8\sqrt{2T\log(2\abs{\c V})}$ with $\Sigma=\frac{16}{(k+1)m}TI$.
Per \textcite{fan2025universal}, up to log factors this is nearly the minimax rate for the symmetric class, and hence for $\c Y$, since $y\mapsto\tfrac12(y+\tfrac1m\1)$ maps the symmetric class into $\c Y$ and halves every learner's regret.
By a similar argument, \cref{cor:random-action-sets} shows that high-entropy action sets (those similar to typical random balanced action sets) are easy for FTPL with bounded reward values. Discussion of the computational tradeoff (the reparametrisation complicates best response) is in \cref{apdx:random-embedding-discussion}. The proof is in \cref{apdx:overlap}. 

\begin{restatable}{proposition}{CorRandomActionSets}\label{cor:random-action-sets} Let $c,\delta\in(0,1)$, $\c V$ be an independent uniform sample of size $N$ from $\mathrm{MSet}(d,m)$, and $\c Y=\cbr{y\in\R^d : 0\leq \pair{y}{v}\leq 1\ \forall v\in\c V}$. If $N \leq \sqrt{\delta}2^{-m/2} \del{\frac{d}{m}}^{(1-c)m/2}$ 
then, with probability at least $1-\delta$ over $\c V$, Gaussian FTPL with $\Sigma=\frac{T}{2cm}I$ has $R_T\le 2\sqrt{T\log(2N)/c}$. 
\end{restatable}

\subsection{Linear transformation symmetry}
\label{subsec:transform}
Let $W\in\R^{d\times {k}}$, $\c Y = \cbr{W u \ : u \in \c{U}}$ for $\c{U} \subseteq \R^k$, and $\c V\subseteq\R^d$ be finite. The linear structure on the losses leads to the same regret bound as IID FTPL on the dually transformed $\c V$: with $\Sigma_1=WW^T$, $L_{\c Y,\c V,\Sigma_1} = L_{\c U,\c V',I}$ where $\c V' = \{W^Tv : v\in\c V\}$. Note that if $\c V$ is binary, then $\c V'$ is generally not. Derivation in \cref{apdx:transform-derivation}. 

\section{Related work}\label{sec:related-work}
\subsection{Structured online learning}\label{sec:games}
Structured online learning has been studied by \textcite{kalai2005efficient,koolen10,cesa2012combinatorial,cohen2015following} among other authors. This setting captures decision-making instances in which the learner's actions correspond to combinatorial objects: picking a path in a graph, picking edges in a tree, selecting $m$ out of $d$ elements, selecting allocations of $d$ resources onto $k$ tasks, and so on. 
Structured actions arise naturally in many games. 
Paths in a graph are actions in network congestion games \cite{rosenthal1973class}, selecting edges in a tree corresponds to (possibly imperfect-information) extensive-form games such as chess and poker \cite{kuhn1953extensive}, and resource allocations are the actions in \emph{Colonel Blotto} and related games \cite{borel1953theory}, which model, for example, election campaigns \cite{laslier2002distributive}. Other examples include dueling games \cite{immorlica2011dueling} and polymatrix games \cite{janovskaja1968equilibrium}.
Online learning provides a formalism for learning in sequential repeated games \cite{cesa2006prediction,haussler2002sequential}.
If a set of agents choose their actions according to no-regret algorithms, their time-averaged behaviour will converge to a coarse correlated equilibrium, with an approximation rate driven by the worst ratio $R_T/T$ across the players.
The present work focuses on the full-information setting. 
Bandit variants, as in \textcite{cesa2012combinatorial,audibert2014regret}, are also of general interest.

\subsection{Non--perturbation-based methods}
In combinatorial games the number of strategies, $\abs{\c{V}}$, is typically much larger than the dimension $d$, but often exhibits structure that makes efficient learning possible. 
When the \emph{convex hull} of the strategy set $\c{V}$ of each player admits efficient oracle access (e.g., membership or separation oracles), online convex optimisation techniques can be used to construct no-regret algorithms. 
Mirror descent, FTRL, and extragradient methods give regret $O(\poly(d)\sqrt T)$.
Optimistic variants, as in \cite{rakhlin2013online,Syrgkanis15,Chen20:Hedging,daskalakis2021near,Anagnostides22:Uncoupled,Soleymani25:Faster,Soleymani25:Cautious}, guarantee $O(\poly(d) \polylog(T))$ rates. 
In some cases, specialised distance-generating functions can be tailored to the specific geometry of the combinatorial set of interest \cite{koolen10,hoda2010smoothing,farina2025better,fan2024optimality}. 
In particular, the \emph{Component Hedge} algorithm of \textcite{koolen10}, whose entropy-based distance-generating function admits polynomial-time proximal steps in many combinatorial settings of interest, guarantees $O(\sqrt{T m \log \abs{\c{V}}})$ regret on $\mathrm{MSet}$, truncated permutations, and spanning trees, where this rate is minimax, for any sequence of rewards $y_t \in [0,1]^d$.
The \emph{kernelized multiplicative weights update algorithm} \cite{farina2022kernelized,takimoto2003path} leads to near-optimal dependence on the dimension of the strategy set. 
In games for which the kernel can be computed efficiently (MSet, Colonel Blotto, extensive-form games, network congestion games, etc.), this achieves $O(\sqrt{T \log \abs{\c{V}} })$ regret, or $O(\log \abs{\c{V}} \polylog(T))$ using optimism, when the value of the game is bounded in $[0,1]$. 
This excludes action sets for which the polyhedral kernel, a weighted enumeration of the actions, is \#P-hard to compute, such as the matchings of \cref{sec:odd-matchings}.
\textcite{fan2025universal} recently showed that $\log\abs{\c{V}}$-dependence is \emph{near optimal} (up to at most a factor $\sqrt{\log d}$).

\subsection{Perturbation-based methods}
An important class of online learning policies is given by \emph{follow-the-perturbed-leader} methods. 
These define the distribution $p_t$ selected by the learner implicitly, by computing the best response to a random perturbation of a summary statistic of the history of the game. 
In particular for a sequence of random functions $z_t : \c{V} \to \R$ representing the perturbations,  FTPL selects the action $
x_t = \argmax_{v\in\c{V}}\sum_{\tau=1}^{t-1} \innerprod{y_\tau}{v} + z_t(v)$.
The perturbation is \emph{linear} if $z_t(v)=\pair{z_t}{v}$ for a random vector $z_t$. The linear case is the focus of the present work.
Linear FTPL is often efficiently implementable, as sampling from known analytic distributions is typically not difficult, and best response oracles are known to be computable using linear programming or combinatorial optimisation methods for a wide range of action sets.
The regret of such methods has been analysed by \textcite{kalai2005efficient}, \textcite{abernethy2014online}, \textcite{abernethy2016perturbation}, \textcite{cohen2015following}, and others, all of which cover cases where the perturbations are IID across coordinates. Other variants of perturbation-based online learning methods have been examined in the literature both as variants of FTPL in the work of \textcite{hutter2005adaptive, devroye2013prediction, van2014follow} and in the relax-and-randomise framework of \textcite{rakhlin2012relax}. 

\subsection{Correlated perturbations}
\textcite{block2022smoothed} analyse FTPL against a smoothed adversary, with perturbations that are mixtures of Gaussian processes determined by the action set and the adversary's base measure. Smoothed adversaries are a weaker model than that considered here. \textcite{dudik2020oracle} and \textcite{block2025small} apply to finite action sets with adversarial rewards, and allow correlated perturbations. Both perturb after applying an embedding of the action space chosen by the learner (the rows of a matrix $\Gamma$, and $[-1,1]$-valued functions $f_x\in L^2(\mu)$, respectively). The embedding need not be linear in the combinatorial representation, and both require the embedding to separate every pair of distinct actions ($\delta$-admissibility and $\rho$-separation). Their guarantees depend on the embedding through the minimal separation (and, for \cite{dudik2020oracle}, its dimension), and on the action set only through $\abs{\c V}$, so they cannot fully exploit the combinatorial structure studied here. On the instance of \cref{sec:odd-matchings}, in the worst case, both are polynomially larger in $m$ than the $O(\sqrt{T\log m})$ of \cref{thm:matchings-theorem}, for every choice of embedding (\cref{apdx:separation-bounds}). 
\textcite{dudik2020oracle} build on the work of  \textcite{syrgkanis2016efficient}, who perturb according to IID Laplace rewards on a separating set of contexts, and \textcite{daskalakis2022learning}, who perturb through a distribution on a random number of random feasible actions of the adversary's play. \textcite{wang2022adaptive} give first-order (small-loss) versions of Generalised FTPL; their bounds also scale with $\log\abs{\c V}$ in the setting of \cref{sec:odd-matchings}.
\Cref{thm:main-result-general-form} works directly on the given representation of the actions, requires each pair of actions to be separated only in proportion to the payoff gap the rewards can create on that pair, and depends on the structure of $\c V$ through the expected maximum perturbed score. 
\textcite{jiang2026adaptive} study an adaptive variant of FTPL for online linear optimisation over matrices of bounded operator norm, where the conditional distribution of the perturbation depends on the history.

\section{Outline of the proof of \cref{thm:main-result-general-form}}\label{sec:body-proofs}
We introduce the notation needed in our proofs in \cref{sec:notation}. Following the FTPL analysis of \textcite{abernethy2014online}, in \cref{sec:local-norm} we decompose the regret as a sum of Bregman divergences with respect to a potential function induced by the FTPL procedure, and bound these divergences by quadratic forms in the Hessian of the potential function (these quadratic forms are known as \emph{local norms}). A technique for controlling these local norms under correlated perturbations was studied by \textcite{terenin2025adversarial} in an infinite-dimensional setting. We develop a variant of their approach involving a reduction to properties of truncated Gaussians in \cref{sec:gaussian-truncation}.
We combine these results to prove \cref{thm:main-result-general-form} in \cref{sec:assembly}. The details are deferred to \cref{apdx:proofs}.

\subsection{Notation}\label{sec:notation}
Let $D=\abs{\c V}$ denote the number of actions and let $V\in\R^{d\times D}$ be the matrix that encodes the actions as columns. 
For $x\in\c {V}$, $\delta_x\in\R^D$ denotes the standard basis vector for $x$'s column in $V$.
The vector of all $1$s in any dimension is denoted $\1$. 
In the lemmas below we assume $\mathrm{rank}(V)=d$ and $\1\in\mathrm{row}(V)$. The proof of \cref{thm:main-result-general-form} reduces the general case to this one (see \cref{pf:main-result} for details). 
Lower-case--upper-case pairs refer to a linear function on $\R^d$ and the vector of length $D$ of its function evaluations at each $v\in \c V$, related according to $Y=V^Ty = (\pair{v}{y})_{v\in\c V} \in \R^{D}$ for $y\in\R^d$. 
We write $Y(v)$ for the entry of $Y\in\R^D$ in the row corresponding to $v\in\c V$.
For a matrix $A$, $A^+$ denotes its Moore--Penrose pseudoinverse. We write SPSD as a shorthand for \emph{symmetric positive semidefinite}.
Let $\one = (V^T)^{+}\1 \in\R^d$, so that, when we assume $\1 \in \mathrm{row}(V)$, $V^T\one = \1$; that is, $\pair{\one}{v}=1$ for every $v\in\c V$. Thus, $\one$ is a representation of the constant function on $\c V$ as a linear function on $\R^d$.
For a given function on actions $G\in\R^D$ we denote the argmax as $x^*_G = \argmax_{v\in\c{V}}G(v)$. We assume that the ties, should they occur, are broken by a predetermined rule that only depends on the set of maximisers (see \cref{apdx:proofs}). With probability one, argmax ties for $x^*_{G+Z}$, where $z\sim N_d(0,\Sigma)$ and $Z=V^Tz$, can only occur for actions $x_1,x_2\in\c V$ where $\Sigma(x_1-x_2)=0$. We write $x^*_{G}(z)$ for $x^*_{G+Z}$.
For $n\in\N$, $[n]=\{1,\dots,n\}$.
 
\subsection{Local norm decomposition}\label{sec:local-norm}
We bound the expected regret by a sum of two terms: (i) a constant initial potential term, and (ii) a sum over time of local norms for each round of the game.
Our upper bounds work with perturbations whose covariance is constant over time---analogous to the use of a constant learning rate in other formalisms; time-varying covariances, as in \textcite{abernethy2014online,terenin2025adversarial}, are not treated here.
The specific form the local norm takes will be the main subject of subsequent analysis.
 
\begin{restatable}{lemma}{LemLocalNormSingular}
\label{lem:local-norm-abernethy-singular}
Let $M\in\R^{D\times D}$ be SPSD, $Z\~ N_{D}(0,M)$, $\Phi(G) = \E\sbr{\max_{v\in\c{V}} (G(v) +Z(v))}$, and $B_\Phi$ denote the Bregman divergence of $\Phi$. Suppose the adversary plays a deterministic sequence $Y_1,\dots,Y_T\in\mathrm{col}(M)$, and let $G_t=\sum_{s=1}^tY_s$. Then the policy $x_t=x^*_{G_{t-1}+Z_t}$, with $Z_1,\dots,Z_T$ IID copies of $Z$, has expected regret $R_T=\max_{v\in\c V}G_T(v)-\sum_{t=1}^T\E\sbr[0]{Y_t(x_t)}$ satisfying
\*[
   \textstyle R_T \leq \Phi(0) + \sum_{t=1}^T B_\Phi(G_t,G_{t-1}),
\*]
and, for $G,Y\in\mathrm{col}(M)$ and $G_\beta=G+\beta Y$,
\*[
   B_\Phi(G+Y,G) = \textstyle\int_0^1 (1-\beta) \E\sbr[0]{Y(x^*_{G_\beta+Z}) \pair{Z}{M^+ Y}} \d \beta.
\*]
\end{restatable}
When $M=V^T\Sigma V$ and $Y_t=V^Ty_t$, the policy in the lemma is Gaussian linear FTPL with covariance $\Sigma$, lifted to $\tilde {\c V} = \{\delta_v : v\in\c V\}$ and $\tilde {\c Y} = \{V^Ty : y \in \c Y\}$, and the actions and regret in the lifted game correspond exactly to those in the original game.
This step is very similar to prior work, except that we allow singular covariances, which require minor modifications.
The resulting form is a direct analog of \textcite{abernethy2016perturbation,abernethy2014online}, but differs slightly from the approach used by \textcite{cohen2015following} for structured concept classes as we express the local norm in terms of the loss values and perturbations \emph{at actions} (in $D$ dimensions), rather than on the \emph{vector representation of actions} (in $d$ dimensions). 
The next lemma establishes an equivalence between the $\R^d$ and $\R^D$ perspectives that will be used to handle non-diagonal covariances.
\begin{restatable}{lemma}{LemLocalNormDDim}
    \label{lem:local-norm-ddim}
    Suppose $\operatorname{rank}(V)=d$, $\Sigma\in\R^{d\times d}$ SPSD, $z\sim N_d(0,\Sigma)$, $Z = V^T z$, $y\in\mathrm{col}(\Sigma)$, $Y=V^T y$, and $G\in\R^D$. Then $\pair{Z}{(V^T\Sigma V)^+Y}=\pair{z}{\Sigma^+y}$ almost surely, and
    \*[\E\sbr[0]{Y(x^*_{G+Z}) \pair{Z}{(V^T\Sigma V)^+ Y}} = \E\sbr[0]{\pair{y}{x^*_G(z)} \pair{z }{\Sigma^{+} y} }.\*]
\end{restatable}

\subsection{Conditional means of truncated Gaussians}\label{sec:gaussian-truncation}
To bound the local norm, we will need two more lemmas.
Before stating them, let us first build intuition by recalling the approach of \textcite{abernethy2014online} in the IID setting.
They use that (i) the rows of the Hessian sum to zero, and (ii) the Hessian is positive on the diagonal and negative on the off-diagonal.
This leads to a linear-algebraic argument for bounding the $L(\infty,1)$ operator norm of the Hessian by twice its trace. 
A similar approach is used by \textcite{cohen2015following} for their extension to combinatorial games.
To proceed, we need appropriate abstract generalisations of these two properties that do not rely on specific symmetries afforded by independent perturbations.

\textcite{terenin2025adversarial} identified that both properties can be reinterpreted probabilistically.
Property (i) corresponds to a balance-of-probability condition involving linear functionals of a truncated Gaussian.
We modify their approach for the present setting and extend it to non-linear functionals using a new argument.

\begin{restatable}{lemma}{LemRowsSumToZero}
\label{lem:rows-sum-to-0}
        If $G\in\R^D$ and $z\~ N_d(0,\Sigma)$ with $\Sigma$ SPSD and $\one\in\mathrm{col}(\Sigma)$, then $\pair{\E[z\given x^*_G(z)] }{\Sigma^{+}\one} = 0$ almost surely.
\end{restatable}

We now turn to property (ii).
With general-covariance perturbations, the matrix of conditional means $\E[\delta_{x^*}Z^T]$ (the Hessian times $M$), which the argument below works with, can have positive off-diagonal entries. With dependent coordinates, flipping the sign of the perturbation in a single coordinate does not lead to an equally probable perturbation. This differs from the IID case, where \textcite{abernethy2014online} use an equiprobability argument for sign flips to show that all off-diagonal entries are non-positive for experts, and \textcite{cohen2015following} use one to bound the off-diagonal entries by the trace for structured action sets.

Property (ii) corresponds to the mean of an upper truncated Gaussian being smaller than its non-truncated analogue.
The Hessian is an expectation over a multivariate Gaussian: if we condition on the value and location of the maximiser and apply the law of total expectation, the inner expectation can be written as the sum of two parts.
The first part quantifies the effect of knowing the pointwise value of the maximum, but not the fact that all other coordinates are smaller.
The second part quantifies the effect of truncation, and is signed.
We adapt this argument to our setting.

The nature of the truncation we use in the present setting differs from prior work as we truncate a $d$-dimensional Gaussian, $z$, based on a system of $D$ linear inequalities. 
Thus, the cumulative distribution function appearing in the second term corresponds to the $D$-dimensional singular Gaussian arising from conditioning $Z=V^T z$ on the same conditions. 
The gradient of this CDF is pushed back down into $\R^d$ by multiplication by $V$. 

\begin{restatable}{lemma}{LemGaussianTruncation}
\label{lem:gaussian-truncation}
    If $G\in\R^D$, $z\~ N_d(0,\Sigma)$ with $\Sigma$ SPSD, and $\one\in\mathrm{col}(\Sigma)$ then
    \*[
        \E\sbr{z \given x^*_G(z), \pair{z}{x^*_G(z)}} & = \mu_* - \Sigma_* V \grad \log F_*(G_*), 
    \*]
    where
    \*[
        \mu_* 
            & = \pair{z}{x^*_G(z)} \frac{\Sigma x^*_G(z)}{\pair{\Sigma x^*_G(z)}{x^*_G(z)}},
        \twocolbreak[\amp] \Sigma_*
            & = \Sigma - \frac{(\Sigma x^*_G(z))(\Sigma x^*_G(z))^T}{\pair{\Sigma x^*_G(z)}{x^*_G(z)}},
    \*]
    and, for $w\~ N_d(\mu_*, \Sigma_*)$, $F_*(b)= \Pr\del{V^T w \leq b }$ and $G_* = (G(x^*_G(z))+\pair{z}{x^*_G(z)})\1 - G$. 
    Moreover, pointwise $0 \leq \grad \log F_*(G_*)$.
\end{restatable}
\begin{remark}
    $V^Tw$ is a singular Gaussian, so $F_*$ may not be differentiable. We write $\Sigma_* V\grad\log F_*(G_*)$ for the directional derivative $-\grad_t \log F_*(G_* - V^T\Sigma_* t)\vert_{t=0}$. See \cref{pf:gaussian-truncation} for further details.
\end{remark}

\subsection{Assembling the bound}\label{sec:assembly}
We bound the local norms appearing in \cref{lem:local-norm-abernethy-singular} using \cref{lem:local-norm-ddim,lem:rows-sum-to-0,lem:gaussian-truncation}. 
To handle $\grad \log F_*(G_*)$, about which it is hard to say much directly beyond non-negativity, we observe, by an argument analogous to one in \textcite{terenin2025adversarial}, that its inner product with a transformation of the vector representing the constant function is tractable.
\begin{restatable}{lemma}{LemConstantFunction}
\label{lem:constant-function}
With the notation of \cref{lem:rows-sum-to-0,lem:gaussian-truncation}, we have
\*[
   & \E[\pair{\grad \log F_*(G_*)}{V^T\Sigma_*\Sigma^+\one}  \given x^*_G(z)]
   \twocolbreak*[][\quad] = \E[\pair{\mu_*}{\Sigma^+ \one}  \given x^*_G(z)]
   \mathrlap{.}
\*]
\end{restatable}
This follows from \cref{lem:rows-sum-to-0,lem:gaussian-truncation}, and allows us to replace $\grad\log F_*(G_*)$ with simpler expressions. 
We are now ready to put the ingredients together, starting by expanding
\*[
    & \E\sbr{\pair{z}{\Sigma^+y} \given x^*_G(z), \pair{z}{x^*_G(z)}}
        \twocolbreak*[][\quad] = \pair{\mu_*}{\Sigma^+ y}-\pair{\Sigma_* V \grad \log F_*(G_*)}{\Sigma^+y }.
\*]
Identifying the worst-case (in  $v\in \c{V}\setminus\{x^*_G(z)\}$) bound on $v^T \Sigma_* \Sigma^+y$ by a multiple of $v^T\Sigma_*\Sigma^+\one$, 
for each $x^*_G(z)$, allows us to bound $\pair{\grad \log F_*(G_*)}{V^T\Sigma_*\Sigma^+ y}$ in terms of $\pair{\grad \log F_*(G_*)}{V^T\Sigma_*\Sigma^+\one}$.
Then we apply \cref{lem:constant-function} to eliminate the part of the expression involving $\grad \log F_*(G_*)$.

\begin{restatable}{lemma}{LemLocalNormBoundL}
\label{lem:loc-norm-bound-L}
Suppose $\c{V}\subset \R^d$ is finite, the corresponding matrix $V$ has $\operatorname{rank}(V)=d$ and $\1\in\operatorname{row}(V)$, $\pair{v}{y}$ is bounded for $y\in\c{Y}, v\in\c{V}$, 
and $\Sigma\in\R^{d\times d}$ is SPSD with $\one\in\mathrm{col}(\Sigma)$ and
$\c{Y}\subset\mathrm{col}(\Sigma)$. Let $y\in\c Y$, $G\in\R^D$ and $z\~ N_d(0,
\Sigma)$. Then, for $L_{\c Y,\c V,\Sigma} $ as in \cref{thm:main-result-general-form},
    \*[
        \E\sbr{\pair{y}{x^*_G(z)} \pair{z}{\Sigma^{+} y} }
             & \leq L_{\c{Y}, \c{V}, \Sigma} \E\sbr{\max_{x\in \c{V}} \abs{\pair{z}{x}}}.
    \*]
\end{restatable}

\noindent
Putting together \cref{lem:local-norm-abernethy-singular,lem:local-norm-ddim,lem:loc-norm-bound-L} gives \cref{thm:main-result-general-form}, with further details in \cref{pf:main-result}.

\section{Discussion}
We present new FTPL regret bounds under anisotropic perturbations for structured online learning. 
We apply these results to a number of existing problems and match the state of the art for FTPL in those cases that had been analysed previously for general action sets, and provide new bounds in the other cases. 
Several questions arise. What other applications benefit from anisotropic
perturbations? Can the improved rate for $\mathrm{MSet}$ from \cite{cohen2015following} be replicated in our framework? 
\textcite{cohen2015following} conjecture that FTPL with non-IID perturbations can achieve optimal regret. \Cref{thm:matchings-theorem} provides an instance with a constrained reward set on which anisotropic Gaussian linear FTPL is minimax optimal and IID Gaussian FTPL is not, but our bound does not determine whether anisotropic Gaussian linear FTPL is minimax optimal on their lower-bound instance. What can be said more generally?
Can an improved bound be proven that is non-vacuous in general when the normal-cone condition fails?
Is there a systematic way to find efficiently computable reparametrisations of combinatorial action sets realising the gains of \cref{subsection:random-embedding-bounded-response}?
When are our upper bounds tight, and what algorithm-specific lower bounds witness their tightness?

\section*{AI Disclosure}
The substance of the main theorem of the present work and its proof were derived without the use of AI. AI, specifically Anthropic's Claude (various versions of Opus and Fable), was used (i) in developing the application in \cref{sec:odd-matchings}; (ii) extending the argument of \cref{thm:random-embedding} to \cref{cor:random-action-sets}; (iii) as a feedback generation tool to check proofs, improve the presentation of the results, simplify the mathematical derivations where it identified strategies to do so, and refine the statement of the main result; and (iv) to identify related work we had missed and suggest relevant comparisons.

\acks{J.N.\ was supported by an NSERC Discovery Grant. A.T.\ was supported by Cornell University, jointly via the Center for Data Science for Enterprise and Society, the College of Engineering, and the Ann S. Bowers College of Computing and Information Science. G.F. was supported in part by the National Science Foundation awards CCF-2443068 and IIS-2552046, the Office of Naval Research grant N000142512296, and an AI2050 Early Career Fellowship.}

\printbibliography

\appendix
\section{Proofs}
\label{apdx:proofs} 
We say  $x,v\in\c V$ are \emph{$\Sigma$-equivalent} if $\Sigma(x-v)=0$. For such pairs, if $y\in\mathrm{col}(\Sigma)$, then $\pair{y}{x}-\pair{y}{v}=0$, and if $z\~ N_d(0,\Sigma)$ then $\pair{z}{x}=\pair{z}{v}$ almost surely, so $\Sigma$-equivalent actions receive equal rewards and equal perturbations. For non-equivalent pairs, $\pair{z}{x-v}$ has positive variance $\pair{x-v}{\Sigma(x-v)}$ and is a continuous random variable, so almost surely $x^*_G(z)$ is unique up to $\Sigma$-equivalence. Assume ties are broken by a fixed deterministic rule that only depends on the set of maximisers; since tied actions have equal rewards when $y\in\mathrm{col}(\Sigma)$, regret does not depend on the rule in that case, and $x^*_G(z)$ is a function of its $\Sigma$-equivalence class.
\subsection{Proof of {\cref{lem:local-norm-abernethy-singular}}}
\label{pf:local-norm-abernethy-singular}

\LemLocalNormSingular*

\begin{proof}
    Combining \cite[Lemma~1.2]{abernethy2016perturbation}, \cite[Lemmas~2, and 7]{abernethy2014online} it is already established that:
    \*[
        R_T \leq \Phi(0) + \sum_{t=1}^T B_{\Phi}(G_t, G_{t-1}),
    \*]
    and that $\Phi$ is twice differentiable when $M$ is invertible. Indeed, they obtain the final formula using a bound on the divergences in the case that $M$ is invertible, which they attribute to \cite[Lemma~2]{nesterov2017random}, and \cite[Section~33]{bhatnagar2007adaptive}. For singular $M$ the decomposition still holds. Its derivation uses only that $\E Z=0$, so that $\max_{v}G_T(v)\le\Phi(G_T)$, and that for $G,Y\in\mathrm{col}(M)$ the map $s\mapsto\Phi(G+sY)$ is differentiable at $s=0$ with derivative $\E[Y(x^*_{G+Z})]$, the learner's expected reward, which is shown below. Here $B_{\Phi}$ is the Bregman divergence along $\mathrm{col}(M)$, which contains every $G_t$ and $Y_t$.

    We need to modify the argument to handle the case that $M$  may be singular (this is the case in which we will apply it). Using the Taylor Remainder theorem with integral remainder, we know that 
    \*[
        &\hspace{-1em} B_{\Phi}(G_t, G_{t-1}) \\
            & = \Phi(G_{t-1}+Y_t) - \Phi(G_{t-1}) - \pair{\grad \Phi(G_{t-1})}{Y_t} \\
            & =\int_0^1 (1-\beta) \pair{Y_t}{\grad^2 \Phi(G_{t-1}+\beta Y_t)Y_t} \d \beta \\ 
            & =  \int_0^1  (1-\beta) \frac{d^2}{ds^2} \Phi(G_{t-1}+\beta Y_t+sY_t) \bigg\vert_{s=0} \d \beta.
    \*]
    Let $\tilde G_{t} = G_{t-1}+\beta Y_t$ for some arbitrary fixed $\beta\in[0,1]$.
    Let $\rho_s(Z)=e^{s \pair{Z}{M^+Y_t} - \frac{s^2}{2} \pair{Y_t}{M^+ Y_t}}$ denote the Radon--Nikodym derivative of the distribution of $Z+sY_t$ with respect to that of $Z$ (Cameron--Martin, for translations within the support $\mathrm{col}(M)$ of the possibly singular Gaussian), so that $\E[f(Z+sY_t)]=\E[f(Z)\rho_s(Z)]$. Changing measure, differentiating under the integral sign (dominated convergence applies because, for $s$ in a bounded interval, the derivative of the integrand is dominated by an integrable function of $Z$), and changing measure back gives:
    \*[
     \frac{d}{ds} \Phi(\tilde G_{t}+sY_t)
        & = \frac{d}{ds} \E\sbr{\max_{v\in\c{V}}([\tilde G_{t} + sY_t+Z](v))} \\
        & = \frac{d}{ds} \E\sbr{\max_{v\in\c{V}}([\tilde G_{t} + Z](v)) \cdot \rho_s(Z)} \\
        & =\E\sbr{\max_{v\in\c{V}}([\tilde G_{t} + Z](v)) \cdot \pair{Z - s Y_t}{M^+ Y_t}\,\rho_s(Z)} \\
        & =\E\sbr{\max_{v\in\c{V}}([\tilde G_{t} + s Y_t + Z](v)) \cdot \pair{Z}{M^+ Y_t}}.
    \*]
    Now, for $G,Y\in\mathrm{col}(M)$, the map $s\mapsto\Psi_Z(G+sY)$, where $\Psi_Z: G\mapsto\max_{v\in \c{V}}(G(v)+Z(v))$, is almost surely differentiable at each fixed $s$ with derivative $\pair{\delta_{x^*_{G+sY+Z}}}{Y}$, since ties only occur between $\Sigma$-equivalent actions (with prob. 1), on which $Y$ is constant. Differentiating under the integral sign again (dominated convergence applies because the difference quotients are bounded by integrable functions of $Z$), we have:
    \*[
     \frac{d^2}{ds^2} \Phi(\tilde G_{t}+sY_t)
        & = \frac{d}{ds} \E\sbr{\max_{v\in\c{V}}([\tilde G_{t} + s Y_t + Z](v)) \cdot \pair{Z}{M^+ Y_t}} \\
        & = \E\sbr{\pair{\delta_{x^*_{\tilde G_t +sY_t +Z}}}{Y_t} \cdot \pair{Z}{M^+ Y_t}}.
    \*]   
    The result follows by plugging in $s=0$.
\end{proof}

\subsection{Proof of \cref{lem:local-norm-ddim}}
\label{pf:local-norm-ddim}

\LemLocalNormDDim*

\begin{proof}
    That $Z\sim N_{D}(0,V^T\Sigma V)$ follows from the linear transformation property of Gaussians.
    Then, that $\pair{Y}{(V^T\Sigma V)^+ Y} = \pair{y}{\Sigma^{+}y}$ follows because 
    $[V(V^T\Sigma V)^{+}V^T]$ is a reflexive generalised inverse of $\Sigma$, so for any $y_1, y_2\in\mathrm{col}(\Sigma)$ we have
    $y_1^T V(V^T\Sigma V)^{+}V^Ty_2 = y_1^{T}\Sigma^+ y_2$.
    The result combines the above.
\end{proof}

\subsection{Proof of \cref{lem:rows-sum-to-0}}
\label{pf:rows-sum-to-0}

\LemRowsSumToZero*

\begin{proof}
    Consider also another function $f:\c{V} \to \R$. Let $F = (f(x))_{x\in\c{V}}$, $Z = V^Tz$ and $M = V^T\Sigma V$.
    First, suppose $f$ is constant on the $\Sigma$-equivalence classes of $\c{V}$. Let $\Phi$ be as in \cref{lem:local-norm-abernethy-singular}. 
    Note that
    \*[
        \Phi(G+s F +u \1)
            & = \E\sbr{ \max_{v \in \c{V}}(G_v+s F_v+u+Z_v)}\\
            & = \E\sbr{ \max_{v \in \c{V}}(G_v+s F_v+Z_v)} +u.
    \*]
    So
    \*[
        \frac{d}{ds} \frac{d}{du} \Phi(G+s F +u \1) = 0.
    \*]
    Now, using the same change of measure argument as in the proof of \cref{lem:local-norm-abernethy-singular} for translation by $u \1$ we have:
    \*[
     \frac{d}{du} \Phi(G+sF +u \1)
        & =\E\sbr{\max_{v\in\c{V}}(G(v) + s F(v) + u\1(v) +  Z(v)) \cdot \pair{Z}{M^+ \1}}.
    \*]
    Now, since ties only occur among $\Sigma$-equivalent actions (with prob. 1), on which $F$ is constant, for $\Psi_Z: G\mapsto\max_{v\in \c{V}}(G(v)+Z(v))$ the map $s\mapsto\Psi_Z(G+sF+u\1)$ is almost surely differentiable at each fixed $s$ with derivative $F(x^*_{G+sF+u\1+Z})$. Differentiating under the integral sign again (dominated convergence applies because the difference quotients are bounded by integrable functions of $Z$), we have:
    \*[
     \frac{d}{ds}  \frac{d}{du}\Phi(G+sF+u\1)
        & = \frac{d}{ds} \E\sbr{\max_{v\in\c{V}}( G(v) + s F(v) + u\1(v) + Z(v)) \cdot \pair{Z}{M^+ \1}} \\
        & = \E\sbr{\pair{\delta_{x^*_{G +sF+u\1 +Z}}}{F} \cdot \pair{Z}{M^+ \1}} \\
        & = \E\sbr{f(x^*_{ G +sF+u\1 +Z}) \cdot \pair{Z}{M^+ \1}}. 
    \*]   
    Thus, applying the tower rule, \cref{lem:local-norm-ddim} with $y=\one$, and substituting at $s=u=0$ in the computation above:
    \*[
    \E[f(x^*_G(z))\pair{\E[z\given x^*_G(z)]}{\Sigma^+\one}]
    & = \E[f(x^*_G(z))\pair{z}{\Sigma^+\one}] \\
    & = \E\sbr{f(x^*_{G+Z})\pair{Z}{(V^T\Sigma V)^+\1}} \\
    & = 0.
    \*]
    For a fixed tie-breaking rule, $x^*_G(z)$ is a function of its $\Sigma$-equivalence class. Thus every function of $x^*_G(z)$ has the form $f(x^*_G(z))$ with $f$ constant on these equivalence classes. Hence the result immediately extends to all $f$.    
    That $\pair{\E[z\given x^*_G(z)] }{\Sigma^{+}\one} = 0$ with probability 1 then follows from the characteristic property of conditional expectation. 
\end{proof}

\subsection{Proof of \cref{lem:gaussian-truncation}}
\label{pf:gaussian-truncation} 
Since $V^Tw$ is a singular Gaussian, whenever $w$ is Gaussian on $\R^d$, then $F_*$ may not be differentiable at $G_*$. 
Write $\Sigma_* V\grad\log F_*(G_*)$ for the directional derivative $-\grad_t \log F_*(G_* - V^T\Sigma_* t)\vert_{t=0}$. 
This directional derivative exists as described below. 
Also write $\pair{\grad\log F_*(G_*)}{V^T\Sigma_* c}$ for $\pair{\Sigma_* V\grad\log F_*(G_*)}{c}$. Lastly, we write $\grad\log F_*(G_*)\geq 0$ as shorthand for the statement that the directional derivative of $\log F_*$ at $G_*$ in the direction of an (entrywise) non-negative $b\in\mathrm{col}(V^T\Sigma_*)$ is non-negative. This follows as $F_*$ is a CDF. The same is true for $F_0$ and $G_0$ appearing in the proof below.

\LemGaussianTruncation*

    \begin{proof}[Proof of \cref{lem:gaussian-truncation}]
        For all $x\in\c{V}$, $\pair{x}{\Sigma x}>0$ since $\one \in\mathrm{col}(\Sigma)$ and $\pair{x}{\one}=1>0$ so $x\not\in\mathrm{ker}(\Sigma)$. Fix $x_0\in\c{V}$, $z_0\in\R$ and note that $[z\given \pair{z}{x_0}=z_0]\~ N_d(\mu_0, \Sigma_0)$ for
        \*[
            \mu_0 
                & = z_0 \frac{\Sigma x_0}{\pair{\Sigma x_0}{x_0}} \\
            \Sigma_0
                & = \Sigma - \frac{(\Sigma x_0)(\Sigma x_0)^T}{\pair{\Sigma x_0}{x_0}}.
        \*]        
        Let 
        $w \~ N_d(\mu_0, \Sigma_0)$ and let $g_0 = G(x_0)$. Then 
        \*[
            & \E[w \given (\forall x\in \c{V})(G(x)+\pair{w}{x} \leq g_0+z_0)]\\
                & = \E[w\given V^T w \leq (g_0+z_0)\1 - G] \\
                & = \mu_0 + \E[w - \mu_0\given V^T (w-\mu_0) \leq (g_0+z_0)\1 - G - V^T\mu_0] \\ 
                & = \mu_0 + \E[u\given V^T u \leq G_0- V^T\mu_0].
        \*]
        where $u = w- \mu_0 \~ N_d(0,\Sigma_0)$, and $G_0 =(g_0+z_0)\1 - G $.
        Now:
        \*[
            & \E[u \one_{V^T u \leq G_0- V^T\mu_0}] \\
                & = \grad_t \big\vert_{t=0} \del{\E \sbr{e^{\pair{t}{u}} \one_{V^T u \leq G_0- V^T\mu_0}}} \\
                & = \grad_t \big\vert_{t=0} \del{e^{\pair{\Sigma_0 t}{t}/2}\E\sbr{e^{\pair{t}{u} - \pair{\Sigma_0 t}{t}/2} \one_{V^T u \leq G_0- V^T\mu_0}} }\\
                & = \grad_t \big\vert_{t=0} \del{e^{\pair{\Sigma_0 t}{t}/2}\E\sbr{e^{\pair{\Sigma_0^{+} (\Sigma_0 t)}{u} - \pair{\Sigma_0^+ (\Sigma_0 t)}{(\Sigma_0 t)}/2} \one_{V^T u \leq G_0- V^T\mu_0}}}.
         \*]
Applying the change of measure formula for translations of Gaussians (essentially Cameron--Martin, but for possibly singular Gaussians in finite dimensions):
        \*[
            & \E[u \one_{V^T u \leq G_0 - V^T\mu_0}] \\
                & = \grad_t \big\vert_{t=0} \del{e^{\pair{\Sigma_0 t}{t}/2}\E\sbr{e^{\pair{\Sigma_0^{+} (\Sigma_0 t)}{u} - \pair{\Sigma_0^+ (\Sigma_0 t)}{(\Sigma_0 t)}/2} \one_{V^T u \leq G_0- V^T\mu_0}}} \\
                & = \grad_t \big\vert_{t=0} \del{e^{\pair{\Sigma_0 t}{t}/2}\E\sbr{\one_{V^T (u+\Sigma_0t) \leq G_0- V^T\mu_0}} }\\
                & = \grad_t \big\vert_{t=0} \del{e^{\pair{\Sigma_0 t}{t}/2}\E\sbr{\one_{V^T u \leq G_0- V^T\mu_0 - V^T \Sigma_0t}} }\\
                & = \grad_t \big\vert_{t=0}\E\sbr{\one_{V^T u \leq G_0 - V^T\mu_0-V^T\Sigma_0 t}} \\
                & = \grad_t \big\vert_{t=0}\E\sbr{\one_{V^T w \leq G_0-V^T\Sigma_0 t}} \\                
                & = -\Sigma_0 V \grad F_0(G_0),
         \*]
        where $F_0(b) = \Pr\del{V^T w \leq b}$.

        Thus:
        \*[ 
            \E[w \given (\forall x\in \c{V})(G(x)+\pair{w}{x} \leq g_0+z_0)]
                & = \mu_0 -\Sigma_0 V \grad \log F_0(G_0). 
        \*]
        Now,
        \*[
            \E[z \given x^*_G(z)=x_0, \pair{z}{x^*_G(z)} = z_0]
                & = \E[w \given (\forall x\in \c{V})(G(x)+\pair{w}{x} \leq g_0+z_0)].
        \*]
        Finally, if $b'\geq 0$ then  $V^T w\leq b \implies V^T w \leq b+b'$. Therefore:
        \*[
            \Pr(V^T w \leq b ) \leq \Pr(V^T w \leq b +b'),
        \*]
        implying $\log F_*$ is increasing and that $\pair{\grad \log F_*(b)}{b'} \geq 0$ for all $b$ and all $b'\geq 0$ with $b'\in\operatorname{col}(V^T\Sigma_*)$. This implies $\grad \log F_*(G_*)\geq 0$ in the sense described above,
        which concludes the proof.
    \end{proof}

\subsection{Proof of \cref{lem:constant-function}}

\LemConstantFunction*
\begin{proof}[Proof of \cref{lem:constant-function}] 
Applying the tower rule and \cref{lem:gaussian-truncation}, 
\*[\E[z\given x^*_G(z)]=\E[\mu_*-\Sigma_*V\grad\log F_*(G_*)\given x^*_G(z)].\*]
Both terms are integrable and $\pair{\mu_*}{\Sigma^+\one}=\pair{z}{x^*_G(z)}/\pair{\Sigma x^*_G(z)}{x^*_G(z)}$, because $\pair{\Sigma x}{\Sigma^+\one}=\pair{x}{\one}=1$ for $x\in\c V$; and $\Sigma_*V\grad\log F_*(G_*)=\mu_*-\E[z\given x^*_G(z),\pair{z}{x^*_G(z)}]$. Taking the inner product with $\Sigma^+\one$ and using $\pair{\E[z\given x^*_G(z)]}{\Sigma^+\one}=0$ (from \cref{lem:rows-sum-to-0}) and invoking the notation of \cref{pf:gaussian-truncation}, $\pair{\grad\log F_*(G_*)}{V^T\Sigma_*\Sigma^+\one}=\pair{\Sigma_*V\grad\log F_*(G_*)}{\Sigma^+\one}$, yields the claim.
\end{proof}

\subsection{Proof of \cref{lem:loc-norm-bound-L}}
\label{pf:loc-norm-bound-L}

\LemLocalNormBoundL*

\begin{proof}
If $L_{\c Y,\c V,\Sigma}=+\infty$ there is nothing to prove. Otherwise, fix $y\in\c Y$ and $\theta:\c Y\to\R$. For $x\in\c V$ let \*[ L_y^\theta(x) = \inf\Big\{\lambda\ge0 \ :\ \del{\forall v\in\c V}\sbr{(\pair{y}{x}-\theta(y))\pair{y}{x-v}\ \le\ \lambda\pair{\Sigma x}{x-v}} \Big\}, \*] and suppose $L^\theta_{y}(x)<\infty$ for all $x\in \c V$. 
Let $\smash{y^\theta} = y-\theta(y)\one \in \mathrm{col}(\Sigma)$ and $Y^\theta = V^Ty^\theta = Y-\theta(y)\1$. Note that 
\*[
(\pair{y}{x}-\theta(y))\pair{y}{x-v} = \pair{\smash{y^\theta}}{x}\pair{\smash{y^\theta}}{x-v} \qquad \forall x,v\in\c V.
\*]
For each $x\in\c V$ the set of $\lambda$ in the definition of $L^\theta_y(x)$ is an intersection of closed sets, so the infimum is attained and
\[\label{eq:Ly-attained}
\pair{\smash{y^\theta}}{x}\pair{\smash{y^\theta}}{x-v}\le L^\theta_y(x)\pair{\Sigma x}{x-v}\qquad\forall v\in\c V.
\]

The local norm is invariant to constant shifts:
\*[
    & \E\sbr{\pair{\smash{y^\theta}}{x^*_G(z)} \pair{z}{\Sigma^{+} \smash{y^\theta}} } \\
        & =  \E\sbr{\pair{y}{x^*_G(z)} \pair{z}{\Sigma^{+} y} } -\theta(y)\E[\pair{y}{x^*_G(z)}\pair{z}{\Sigma^+\one}]-\theta(y)\E\pair{z}{\Sigma^+y}+\theta(y)^2\E\pair{z}{\Sigma^+\one} \\
        & = \E\sbr{\pair{y}{x^*_G(z)} \pair{z}{\Sigma^{+} y} },
\*]
where the last two terms of the expansion vanish as $\E z=0$, and the second term vanishes by the tower rule and \cref{lem:rows-sum-to-0}.

Then, using the tower rule and \cref{lem:gaussian-truncation}:
    \[
        & \E\sbr{\pair{y}{x^*_G(z)} \pair{z}{\Sigma^{+} y} } \notag\\
            & = \E\sbr{\pair{\smash{y^\theta}}{x^*_G(z)} \pair{z}{\Sigma^{+} \smash{y^\theta}} } \notag\\
            & = \E\sbr{\pair{\smash{y^\theta}}{x^*_G(z)} \pair{\E[z \given x^*_G(z), \pair{z}{x^*_G(z)}]}{\Sigma^{+} \smash{y^\theta}} } \notag\\
            & = \E\sbr{\pair{\smash{y^\theta}}{x^*_G(z)} \pair{\mu_* - \Sigma_*V \grad\log F_*(G_*)}{\Sigma^{+} \smash{y^\theta}} }
            \label{eq:expanded-local-norm}.
    \]
    First:
    \*[
        \pair{\smash{y^\theta}}{x^*_G(z)}\pair{\mu_*}{\Sigma^{+}\smash{y^\theta}}
            & =  \frac{\pair{z}{x^*_G(z)}\pair{\smash{y^\theta}}{x^*_G(z)}^2}{\pair{\Sigma x^*_G(z)}{x^*_G(z)}}.
    \*]
    Second, letting $a_v=\pair{v}{\Sigma x^*_G(z)}/\pair{x^*_G(z)}{\Sigma x^*_G(z)}$, by \cref{eq:Ly-attained}:
\*[ 
    - \pair{\smash{y^\theta}}{x^*_G(z)}  V^T \Sigma_*\Sigma^{+} \smash{y^\theta}
    & = - \pair{\smash{y^\theta}}{x^*_G(z)} Y^\theta + \pair{\smash{y^\theta}}{x^*_G(z)}^2 \frac{V^T\Sigma x^*_G(z)}{\pair{\Sigma x^*_G(z)}{x^*_G(z)}} \\
    & = \del{- \pair{\smash{y^\theta}}{x^*_G(z)} \pair{\smash{y^\theta}}{v} + \pair{\smash{y^\theta}}{x^*_G(z)}^2 \frac{v^T\Sigma x^*_G(z)}{\pair{\Sigma x^*_G(z)}{x^*_G(z)}}}_{v\in\c{V}} \\
    & = \del{\pair{\smash{y^\theta}}{x^*_G(z)}\pair{\smash{y^\theta}}{x^*_G(z)-v}-\pair{\smash{y^\theta}}{x^*_G(z)}^2(1-a_v)}_{v\in\c{V}}\\
    & \leq \del{L^\theta_y(x^*_G(z)) \pair{\Sigma x^*_G(z)}{x^*_G(z)-v} -\pair{\smash{y^\theta}}{x^*_G(z)}^2(1-a_v)}_{v\in\c{V}}\\
    & = \del{\del{L^\theta_y(x^*_G(z))\pair{\Sigma x^*_G(z)}{x^*_G(z)} - \pair{\smash{y^\theta}}{x^*_G(z)}^2} (1-a_v)}_{v\in\c{V} }.
\*]
A similar calculation, also using $\Sigma\Sigma^+\one=\one$ and $V^T\one=\1$, gives $V^T\Sigma_*\Sigma^+\one = \del{1-a_v}_{v\in\c V}$.
Thus, entrywise,
\*[
- \pair{\smash{y^\theta}}{x^*_G(z)}  V^T \Sigma_*\Sigma^{+} \smash{y^\theta}
    & \leq \del{L^\theta_y(x^*_G(z))\pair{\Sigma x^*_G(z)}{x^*_G(z)} - \pair{\smash{y^\theta}}{x^*_G(z)}^2} V^T\Sigma_*\Sigma^+\one.
\*]
The difference of the right- and left-hand sides of this inequality is $V^T\Sigma_*$ applied to some vector, and thus is in $\mathrm{col}(V^T\Sigma_*)$. It is also entrywise non-negative. Since $\grad\log F_*(G_*)\ge0$ entrywise in the sense described above, we have the inequality below.
The subsequent equality follows from \cref{lem:constant-function} and the formula for $\mu_*$.
\*[
& \E\sbr{-\pair{\smash{y^\theta}}{x^*_G(z)}\pair{\Sigma_*V\grad\log F_*(G_*)}{\Sigma^+\smash{y^\theta}}\given x^*_G(z)} \\
    & \le \del{L^\theta_y(x^*_G(z))\pair{\Sigma x^*_G(z)}{x^*_G(z)} - \pair{\smash{y^\theta}}{x^*_G(z)}^2}\,\E\sbr{\pair{\grad\log F_*(G_*)}{V^T\Sigma_*\Sigma^+\one}\given x^*_G(z)} \\
    & = \del{L^\theta_y(x^*_G(z))\pair{\Sigma x^*_G(z)}{x^*_G(z)} - \pair{\smash{y^\theta}}{x^*_G(z)}^2}\,\frac{\E\sbr{\pair{z}{x^*_G(z)}\given x^*_G(z)}}{\pair{\Sigma x^*_G(z)}{x^*_G(z)}}.
\*]
Substituting into \cref{eq:expanded-local-norm},
\*[
& \E\sbr{\pair{\smash{y^\theta}}{x^*_G(z)}\pair{z}{\Sigma^+\smash{y^\theta}}}\\
    & \le\E\sbr{\frac{\pair{\smash{y^\theta}}{x^*_G(z)}^2+\del{L^\theta_y(x^*_G(z))\pair{\Sigma x^*_G(z)}{x^*_G(z)} - \pair{\smash{y^\theta}}{x^*_G(z)}^2}}{\pair{\Sigma x^*_G(z)}{x^*_G(z)}}\,\E\sbr{\pair{z}{x^*_G(z)}\given x^*_G(z)}} \\
    & =\E\sbr{L^\theta_y(x^*_G(z))\pair{z}{x^*_G(z)}} \\
    & \le\E\sbr{\max_{x\in\c V}L^\theta_y(x)\pair{z}{x}}.
\*]

Next, let
\*[
L_{\c Y,\c V,\Sigma}^\theta 
    & = \inf\Big\{\lambda\ge0 \ :\ (\pair{y}{x}-\theta(y))\pair{y}{x-v}\ \le\ \lambda\pair{\Sigma x}{x-v}
\quad \forall y\in\c Y,\ x,v\in\c V\Big\}.
\*]
Then
\*[
    \E\sbr{ \max_{x\in \c{V}} L^\theta_y(x) \pair{z}{x}}
        & \leq \E\sbr{ \max_{x\in \c{V}} L^\theta_y(x) \abs{\pair{z}{x}}} 
        \leq L^\theta_{\c{Y}, \c{V}, \Sigma} \E\sbr{ \max_{x\in \c{V}}\abs{\pair{z}{x}}}.
\*]
Putting these together, for every $\theta:\c Y\to\R$ with $L^\theta_{\c Y,\c V,\Sigma}<\infty$, 
\*[
\E\sbr{\pair{y}{x^*_G(z)} \pair{z}{\Sigma^{+} y} }
    & \leq L^\theta_{\c{Y}, \c{V}, \Sigma} \E\sbr{ \max_{x\in \c{V}}\abs{\pair{z}{x}}}.
\*]
Such $\theta$ exist, since $L_{\c Y,\c V,\Sigma}<\infty$, and $L_{\c Y,\c V,\Sigma} = \inf_\theta L^\theta_{\c Y,\c V,\Sigma}$. Thus
\*[
\E\sbr{\pair{y}{x^*_G(z)} \pair{z}{\Sigma^{+} y} }
    & \leq \inf_{\theta\colon \c Y\to\R} L^\theta_{\c{Y}, \c{V}, \Sigma} \E\sbr{ \max_{x\in \c{V}}\abs{\pair{z}{x}}} =L_{\c{Y}, \c{V}, \Sigma} \E\sbr{ \max_{x\in \c{V}}\abs{\pair{z}{x}}}.
\*]
\end{proof}
\subsection{Proof of \cref{thm:main-result-general-form}}\label{pf:main-result}
\ThmMainResult*
\begin{proof}
For an oblivious adversary (one that fixes the sequence $y_{1:T}\in\c Y^T$ in advance) the expected regret is $r_T(y_{1:T})=\max_{x\in\c V}\pair{x}{g_T}-\sum_{t=1}^T\int \pair{y_t}{\smash{x^*_{G_{t-1}}}(z)} \gamma(\d z)$ where $\gamma$ is the marginal law of $z_t$ and $G_t=V^Tg_t$, and the argument below bounds $r_T(y_{1:T})$ for every such sequence. For an adaptive adversary, since $z_t \indep (x_{1:(t-1)},y_{1:t})$, the conditional expected reward in round $t$ given the past and $y_t$ is $\int \pair{y_t}{\smash{x^*_{G_{t-1}}}(z)} \gamma(\d z)$. By a standard iterated conditioning argument, the expected regret is $\E[r_T(y_{1:T})]$, which satisfies the same bound we prove below, since the bound holds pointwise for $r_T(y_{1:T})$. Thus, for the derivation below consider a fixed sequence $y_{1:T}\in\c Y^T$ and write $R_T$ for $r_T(y_{1:T})$.

Assume first that $\one \in \mathrm{col}(\Sigma)$, $\c Y\subset\mathrm{col}(\Sigma)$, $\1\in\mathrm{row}(V)$, and $\mathrm{rank}(V)=d$. 
Let $M=V^T\Sigma V$, $Z=V^Tz\sim N_{D}(0,M)$, $G_t=V^Tg_t$ and $Y_t=V^Ty_t$. Gaussian FTPL on $\c V$ with $z\sim N_d(0,\Sigma)$ yields the same actions and rewards as the policy of \cref{lem:local-norm-abernethy-singular}. $Y_t\in\mathrm{col}(M)$ since $\mathrm{col}(M)=V^T\mathrm{col}(\Sigma)$ and $y_t\in\c Y\subseteq\mathrm{col}(\Sigma)$. Applying \cref{lem:local-norm-abernethy-singular}:
\*[
R_T \le \E\sbr[2]{\max_{v\in\c V}\pair{z}{v}}+\sum_{t=1}^T\int_0^1(1-\beta)\,\E\sbr{Y_t(x^*_{G_{t-1}+\beta Y_t+Z})\pair{Z}{M^+Y_t}}\d\beta,
\*]
using $\Phi(0)=\E[\max_{v}\pair{z}{v}]$. By \cref{lem:local-norm-ddim,lem:loc-norm-bound-L}, each expectation is at most $L_{\c Y,\c V,\Sigma}\,\E[\max_{v}\abs{\pair{z}{v}}]$, uniformly in $G_{t-1}, Y_t, \beta$. Since $\int_0^1(1-\beta)\d\beta=\frac12$, this proves the first bound under the additional assumptions.

For the general case (removing the additional assumptions that $\c Y\subset\mathrm{col}(\Sigma)$, $\one \in\mathrm{col}(\Sigma)$, $\1\in\mathrm{row}(V)$, and $\mathrm{rank}(V)=d$), if $L_{\c Y,\c V,\Sigma}=\infty$ there is nothing to prove, so we assume $L_{\c Y,\c V,\Sigma}<\infty$. 
If $L_{\c Y,\c V,\Sigma}<\infty$ and $x,v$ are $\Sigma$-equivalent then they must receive the same payoff for every reward vector $y$. To see this, consider the $(x,v)$ and $(v,x)$ constraints in the definition of $L_{\c Y,\c V,\Sigma}$ for a $\Sigma$-equivalent pair $x,v$ and for an arbitrary feasible pair $\theta_0,\lambda_0$:
\*[
(\pair{y}{x}-\theta_0(y))\pair{y}{x-v}&\le \lambda_0 \pair{\Sigma x}{x-v}=0, \quad \text{and}\\
(\pair{y}{v}-\theta_0(y))\pair{y}{v-x}&\le \lambda_0 \pair{\Sigma v}{v-x}=0.
\*]
Adding these gives $\pair{y}{x-v}^2\leq 0$.

Let $\epsilon\geq 0$, $R = \max_{v\in\c V}\norm{v}$. 
Let $\phi'(v) = (v,(R^2-\norm{v}^2)^{1/2},1)$ for $v\in\c V$.
Let $d_1=\mathrm{dim}(\mathrm{span}(\{\phi'(v) \ : v\in \c V\}))$ and $U\in\R^{(d+2)\times d_1}$ have orthonormal columns spanning $\mathrm{span}(\{\phi'(v) \ : v\in \c V\})$ (produced by the Gram--Schmidt procedure, say). 
Let $\phi(v) = U^T \phi'(v) $ for $v\in\c V$ and let $\psi(y) = U^T (y,0,0)$ for $y\in \R^d$.
Since $U$ has orthonormal columns and spans $\mathrm{span}(\{\phi'(v) \ : v\in \c V\})$, we have $U\phi(x)= \phi'(x)$ for all $x\in \c V$.
Hence $\phi$ is injective and $\pair{\psi(y)}{\phi(v)}=\pair{(y,0,0)}{\phi'(v)}=\pair{y}{v}$ for $y\in\R^d$, $v\in\c V$.
Let $\c V_1 = \{\phi(v) \ : \ v\in \c V \}$ and $V_1$ be the matrix with columns the elements of $\c V_1$ in the order corresponding to the elements of $\c V$ appearing in $V$.
Let $\c Y_1 = \{\psi(y) \ : \ y\in \c Y\}$.
We consider a modified version of the game and FTPL instantiation where the learner takes actions in $\c V_1$, the adversary selects rewards $\psi(y_1),\dots,\psi(y_T)\in\c Y_1$, and the learner plays FTPL with covariance $\Sigma_\epsilon=U^T\mathrm{diag}(\Sigma,0,0)U+\epsilon I_{d_1}$.
By construction, $\1\in\mathrm{row}(V_1)$, since $\1$ is a row of the unreduced action matrix and the reduction by $U$ preserves the row space; $\mathrm{rank}(V_1)=d_1$; and, when $\epsilon>0$, $\Sigma_\epsilon$ is positive definite, so $\c Y_1\subset\mathrm{col}(\Sigma_\epsilon)$ and $\one_1 = (V_1 V_1^T)^{-1} V_1 \1 \in \mathrm{col}(\Sigma_\epsilon)$ ($\one_1$ is a linear function representation of the constant function on $\c V_1$).

We consider coupled instantiations of the game for all values of $\epsilon$ where the Gaussian noise for instantiation $\epsilon$ is given by $z^{(\epsilon)}_t =  U^T (z_t,0,0) + \sqrt{\epsilon} w_t$ for $z_t$ IID $N_d(0,\Sigma)$ and $w_t$ IID $N_{d_1}(0,I_{d_1})$ independent of each other. Note that $R_T$ for the original instantiation with $(\c V, \c Y, \Sigma)$ is equal to $R_T^{(0)}$ by construction, since $\pair{\phi(v)}{\psi(y)}=\pair{v}{y}$ for all $v\in\c V$ and $y\in \R^d$; this applies to the rewards and, since $z^{(0)}_t=\psi(z_t)$, to the perturbations.
Let $R_T^{(\epsilon)}$ be the regret for instantiation $\epsilon$. 
We have that $R_T^{(\epsilon)}\to  R_T^{(0)} = R_T$ as $\epsilon \to 0$. This follows because, for every round $t$, there is a random minimum gap separating all values of $\pair{g_{t-1}+z_t}{v}$ for actions that are not $\Sigma$-equivalent (since $\pair{z_t}{x-v}$ has an absolutely continuous distribution when $x,v$ are not $\Sigma$-equivalent and there are finitely many pairs) and $\max_{v_1\in \c V_1}\abs{\pair{w_t}{v_1}}$ is almost surely finite, so the action selected in the $\epsilon$ instantiation is almost surely $\Sigma$-equivalent to the action selected by the $\epsilon=0$ instantiation, and therefore receives the same payoff, for all sufficiently small $\epsilon$. Since the payoffs are bounded the limit $R_T^{(\epsilon)}\to  R_T^{(0)} = R_T$ as $\epsilon \to 0$ follows by the bounded convergence theorem.

When $\epsilon>0$ the first part of the proof applies to the $\epsilon$-instantiation of the problem and bounds $R_T^{(\epsilon)}$ in terms of $L_{\c Y_1, \c V_1, \Sigma_\epsilon}$, an expected Gaussian maximum and an expected Gaussian absolute maximum. 

Writing $z^{(\epsilon)}=z^{(0)}+\sqrt\epsilon\,w$ for the perturbation in a single round, the expected Gaussian maxima for the $\epsilon$-instantiation converge as $\epsilon\to 0$ to those of the original problem by the dominated convergence theorem. The random maxima converge almost surely because the maximum of finitely many continuous functions is a continuous function, and for $\epsilon\le1$ they are dominated by $\max_{v_1\in \c V_1} \abs{\pair{z^{(0)}}{v_1}}+\max_{v_1\in \c V_1} \abs{\pair{w}{v_1}}$, which is integrable.

Suppose $(\theta_0,\lambda_0)$ is a feasible pair in the definition of $L_{\c Y,\c V,\Sigma}$. Reward vectors that yield the same payoff vector impose the same constraints on $\theta$, so without loss of generality, $\theta_0$ depends on $y$ only through its payoff vector $V^T y$. Moreover, $\psi(y)=\psi(y')$ if and only if $y$ and $y'$ yield the same payoff vector, since $\pair{\psi(y)}{\phi(v)}=\pair{y}{v}$ for all $v\in\c V$ and the vectors $\phi(v)$ span $\R^{d_1}$. Hence $\theta_1:\c Y_1\to\R$ given by $\theta_1(\psi(y)) =\theta_0(y)$ is well defined.
 Then, for all $x,v\in \c V$ and $y\in\c Y$ we have
\*[
    (\pair{y}{x}-\theta_0(y))(\pair{y}{x-v}) \leq \lambda_0 \pair{\Sigma x}{x-v};
\*]
and
\*[
(\pair{y}{x}-\theta_0(y))(\pair{y}{x-v})
    & = (\pair{\psi(y)}{\phi(x)}-\theta_1(\psi(y)))(\pair{\psi(y)}{\phi(x)-\phi(v)});
\*]
and
\*[
\pair{\Sigma_\epsilon \phi(x)}{\phi(x)-\phi(v)} 
    & = \pair{\mathrm{diag}(\Sigma,0,0) U \phi(x)}{U(\phi(x)-\phi(v))}  + \epsilon \pair{\phi(x)}{\phi(x)-\phi(v)} \\
    & = \pair{\mathrm{diag}(\Sigma,0,0) \phi'(x)}{\phi'(x)-\phi'(v)}  + \epsilon \pair{U^T\phi'(x)}{U^T\phi'(x)-U^T\phi'(v)} \\
    & = \pair{\Sigma x}{x-v} + \epsilon \pair{\phi'(x)}{\phi'(x)-\phi'(v)} \\
    & = \pair{\Sigma x}{x-v} + \epsilon \del{(R^2+1) - \pair{\phi'(x)}{\phi'(v)}} \\
    & \geq \pair{\Sigma x}{x-v},
\*]
where the last inequality follows by Cauchy--Schwarz since $\norm{\phi'(v)}^2 = R^2+1$ for every $v\in\c V$.
Thus $(\theta_1,\lambda_0)$ is a feasible pair in the definition of $L_{\c Y_1,\c V_1,\Sigma_\epsilon}$. Hence $L_{\c Y_1,\c V_1,\Sigma_\epsilon}\le L_{\c Y,\c V,\Sigma}$.

Applying the regret bound proved above to the $\epsilon$-instantiation, and the inequality above,
\*[
R_T^{(\epsilon)}\le\E\sbr[2]{\max_{v_1\in\c V_1}\pair{z^{(\epsilon)}}{v_1}}+\frac12TL_{\c Y,\c V,\Sigma}\,\E\sbr[2]{\max_{v_1\in\c V_1}\abs{\pair{z^{(\epsilon)}}{v_1}}}.
\*]
Letting $\epsilon\to0$, the left-hand side converges to $R_T$ and the right-hand side to the right-hand side of the theorem's first bound.

For the second bound, let $\Sigma=c\Sigma_1$ with $c>0$ and $L_1=L_{\c Y,\c V,\Sigma_1}$. The right-hand side of every constraint defining $L$ scales by $c$, so $L_{\c Y,\c V,c\Sigma_1}=L_1/c$. With $z=\sqrt c\,w$, $\E\max_v\pair{z}{v}\le\sqrt c\,\E\max_v\abs{\pair{w}{v}}$ and $\E\max_v\abs{\pair{z}{v}}=\sqrt c\,\E\max_v\abs{\pair{w}{v}}$, so
\[\label{eq:mainthm-second-bound-pf}
R_T\le\del{\sqrt c+\frac{TL_1}{2\sqrt c}}\E\sbr[2]{\max_{v\in\c V}\abs{\pair{w}{v}}}.
\]
This bound is optimised over $c>0$ at $c=\frac12TL_1$ with optimal value $\sqrt{2TL_1}\E\sbr[2]{\max_{v\in\c V}\abs{\pair{w}{v}}}$. 

If $L_1$ equals $0$ then all actions receive the same reward (for any feasible $(\theta,\lambda)$, adding the constraints for $(x,v)$ and $(v,x)$ gives $\pair{y}{x-v}^2\le\lambda\pair{x-v}{\Sigma_1(x-v)}$, and if $L_1=0$ then $\lambda$ can be taken arbitrarily small), so the regret of any algorithm is $0$ and the bound still holds in this case.

Finally, for any $\bar L \ge L_1$ with $\bar L>0$, taking $c=\frac12T\bar L $ optimises the corresponding loosened bound with the corresponding optimal value $\sqrt{2T\bar L}\E\sbr[2]{\max_{v\in\c V}\abs{\pair{w}{v}}}$, and clearly yields a valid bound on the regret by inspection of \cref{eq:mainthm-second-bound-pf}.

\end{proof}
\section{Applications and examples}
\label{apdx:applications} 
In this section, whenever $\c V\subseteq\{0,1\}^d$ we identify each action $v\in \c V$ with the set $\{i\in \{1,\dots,d\} \ :\ v_i=1\}$. For $x_1,x_2\in\c{V}$, $x_1\setminus x_2$ denotes the vector in $\{0,1\}^d$ corresponding to their set difference and $\abs{x_1} = \norm{x_1}_1$ denotes the cardinality of the set corresponding to $x_1$.
\subsection{Derivation for \cref{subsec:koolen-general}}
\label{apdx:koolen-general-derivation}
We apply \cref{thm:main-result-general-form} for $\Sigma_1 = I$. To compute $L_{[0,1]^d,\c{V}, I}$, fix $y\in[0,1]^d$ and $x_1,x_2\in\c{V}$ with $x_1\not\subseteq x_2$ (pairs with $x_1\subseteq x_2$ do not constrain $\lambda$, since $\pair{x_1}{x_1-x_2}=0$ and $\pair{y}{x_1}\pair{y}{x_1-x_2}\le0$ as $y\ge0$). Then
\*[
     \frac{\pair{y}{x_1}^2 -\pair{y}{x_1}\pair{y}{x_2}}{\pair{x_1}{\Sigma_1 x_1}- \pair{x_2}{\Sigma_1 x_1}}
    &  \leq \frac{\pair{y}{x_1}\pair{y}{x_1\setminus x_2}}{\abs{x_1\setminus x_2}}
     \leq m
\*]
and thus $L_{[0,1]^d,\c{V}, I} \leq m$. From \cref{thm:main-result-general-form}, for $\Sigma = \frac{1}{2} m T I$ and $w\~ N_d(0,I)$,
\*[
    R_T
        & \leq \sqrt{2 T m} \E[\max_{v\in\c{V}} \abs{\pair{v}{w}}] \leq 2 \sqrt{T m^2 \log(2\abs{\c{V}})}
\*]
where the last inequality follows from Gaussian maximal inequalities when the variance is bounded by $m$, as it is for the process $\del{\pair{v}{w}}_{v\in\c{V}}$.

For $\c{V} = \mathrm{MSet}(d,m)$ \textcite{cohen2015following} achieve a better bound of $O(\sqrt{T m \log \abs{\c{V}}} )$ matching the minimax rate. We do not (yet) have a generalisation of the argument they use in that case to anisotropic perturbations, though we consider this an important extension for future work.

There is not a clear way to improve this bound on $L_{[0,1]^d,\c{V}, \Sigma_1}$ in general for all settings just by tuning $\Sigma_1$. In order to improve the bound by better selection of $\Sigma_1$ we would want the right-hand side of all the constraints defining $L$ to be larger, so we would need the correlations between actions with high overlap to be smaller. But for symmetric permutation-invariant problems we would expect $\Sigma$ to also be permutation-invariant, and hence correspond to an exchangeable covariance. The exchangeable covariance in dimension $d$ cannot have correlations below $-1/(d-1)$, and introducing this amount of negative correlation is not adequate to improve the order of the bound, though it can improve it by an $O(1)$ factor of $\frac{d-1}{d}$.

\subsection{Derivation for \cref{subsec:koolen-rectangle}}
\label{apdx:koolen-rectangle-derivation}
We apply \cref{thm:main-result-general-form} with $\Sigma_1 = \mathrm{diag}(s_i \ : i\in[d])$. For $y\in \c{Y}$ and $x_1\neq x_2 \in \c{V}$ and $x_1\not\subseteq x_2$ (pairs with $x_1\subseteq x_2$ do not constrain $\lambda$, since $\pair{\Sigma_1 x_1}{x_1-x_2}=0$ and $\pair{y}{x_1}\pair{y}{x_1-x_2}\le0$ as $y\ge0$),
\*[
     \frac{\pair{y}{x_1}^2 -\pair{y}{x_1}\pair{y}{x_2}}{\pair{x_1}{\Sigma_1 x_1}- \pair{x_2}{\Sigma_1 x_1}}
     & \leq \frac{\pair{y}{x_1}\pair{y}{x_1 \setminus x_2}}{\pair{x_1}{\Sigma_1 x_1}- \pair{x_2}{\Sigma_1 x_1}}
     \leq \sum_{i=0}^{m-1} s_{(d-i)} \stackrel\Delta{=} \lambda_{s,m},
\*]
so $L_{\c Y,\c V,\Sigma_1}\le\lambda_{s,m}$. \cref{thm:main-result-general-form} gives $R_T \le \sqrt{2T\lambda_{s,m}}\E\sbr{\max_{v\in\c V}\abs{\pair{v}{w}}}$ for $\Sigma=\tfrac12\lambda_{s,m}T\Sigma_1$ and $w\sim N_d(0,\Sigma_1)$.
Applying the Gaussian maximal inequality, using  $\Var\pair{v}{w}=\sum_i v_is_i\le\lambda_{s,m}$, gives 
\*[\E\max_{v}\abs{\pair{v}{w}}\le\sqrt{2\lambda_{s,m}\log(2\abs{\c V})}.\*]
Hence $R_T\le2\lambda_{s,m}\sqrt{T\log(2\abs{\c V})}$. 

For the isotropic comparison, for $y\in\c Y$ and $x,v\in\c V$ with $\pair{y}{x-v}\ge0$ we have $\pair{y}{x-v}\le\pair{y}{x\setminus v}\le \lambda_{s,\abs{x\setminus v}}$ and $\pair{y}{x}\le\lambda_{s,m}$, while pairs with $\pair{y}{x-v}<0$ satisfy the constraint trivially; so $L_{\c Y,\c V,I}\le s_{\max}\lambda_{s,m}$ (the case $\abs{x\setminus v}=1$ being the worst case). Using \cref{thm:main-result-general-form} and the Gaussian maximal inequality with $\Var\pair{v}{w'}=\abs{v}\le m$ for $w'\sim N_d(0,I)$, we have $R_T\le2\sqrt{m\, s_{\max}\lambda_{s,m}T\log(2\abs{\c V})}$.

\subsection{Derivation for \cref{subsec:farina-general}}
\label{apdx:farina-general-derivation}
We apply \cref{thm:main-result-general-form} for $\Sigma_1 = I$. To compute $L_{\c{Y},\c{V}, I}$, fix $y\in\c Y$ (so $\pair{y}{v}\in[0,1]$ for every $v\in\c V$) and distinct $x_1,x_2\in\c V$ with $\pair{x_2}{x_1}<\pair{x_1}{x_1}$ (pairs with $\pair{x_2}{x_1}=\pair{x_1}{x_1}$ have $x_1\subseteq x_2$, so $\pair{y}{x_1-x_2}\le0$ and $\pair{y}{x_1}\ge0$, and are irrelevant to determining $L$). Since $x_1,x_2\in\{0,1\}^d$ this gives $\pair{x_1}{x_1}-\pair{x_2}{x_1}=\abs{x_1\setminus x_2}\ge 1$. Writing $a=\pair{y}{x_1}\in[0,1]$ and $b=\pair{y}{x_2}\in[0,1]$,
\*[
     \frac{\pair{y}{x_1}^2 -\pair{y}{x_1}\pair{y}{x_2} }{ \pair{x_1}{x_1}- \pair{x_2}{x_1}} \;=\; \frac{a(a-b)}{\abs{x_1\setminus x_2}} \;\leq\; \max(0,a(a-b)) \;\leq\; 1,
\*]
where the last inequality uses $a\le 1$ and either $a-b\in[0,1]$ (giving $a(a-b)\le 1$) or $a-b<0$ (giving $a(a-b)\le 0$). Thus $L_{\c{Y},\c{V}, I} \leq 1$. From \cref{thm:main-result-general-form}, with $\Sigma = \tfrac12 T I$ and $w\sim N_d(0,I)$,
\*[
    R_T
        & \leq \sqrt{2 T} \E[\max_{v\in\c{V}} \abs{\pair{v}{w}}] \leq 2 \sqrt{T m \log(2\abs{\c{V}})} ,
\*]
where the last inequality follows from standard Gaussian maximal inequalities when the variance is bounded by $m$, as it is for the process $\del{\pair{v}{w}}_{v\in\c{V}}$.

\paragraph{Discussion of comparisons.} Since $\c{Y}\subset [0,1]^d$ the regret bounds for structured online learning can be applied, but they will not be tight. For payoffs in $[-1,1]$, the minimax rate was shown to be between $\Omega(\smash{\sqrt{T\log\abs{\c{V}} / \log(d)}})$ and $O(\sqrt{T\log\abs{\c{V}}})$ by \textcite{fan2025universal}. Payoffs here lie in $[0,1]$, so the upper bound applies to this class. This is lower than the minimax rate for the structured online learning setting. Applying the results of \textcite{cohen2015following} would yield a regret of $O(m\sqrt{T\log\abs{\c{V}}})$ for FTPL. This is a factor of $m$ worse than what one would achieve with exponential weights on the individual actions, which is $O(\sqrt{T\log\abs{\c{V}}})$, and may even be suboptimal up to log factors. Our results improve on what can be achieved with FTPL tuned for the structured online learning setting, to $O(\sqrt{Tm\log\abs{\c{V}}})$, in general. \cref{subsection:random-embedding-bounded-response} shows that FTPL applied to a random reparametrisation of the problem can bring this down further to $O(\sqrt{T\log\abs{\c{V}}})$, matching exponential weights on the individual actions, and that this finer bound holds for typical random equicardinality subsets.

\subsection{Derivation for \cref{subsec:transform}}
\label{apdx:transform-derivation}
Fix $u\in\c{U}$, $\theta\in\R$ and $x_1,x_2\in\c{V}$, and let $y=Wu$. Then
\*[
    (\pair{y}{x_1}-\theta)\pair{y}{x_1-x_2} 
        &= (\pair{u}{W^Tx_1}-\theta)\pair{u}{W^T(x_1-x_2)} \\
    \pair{\Sigma_1 x_1}{x_1-x_2} 
        & = \pair{W^Tx_1}{W^T(x_1-x_2)},
\*]
so the constraints on $\lambda$ defining $L_{\c{Y},\c{V}, \Sigma_1}$ and $L_{\c{U},\c{V'}, I}$ coincide for every $x_1,x_2,u$, and $L_{\c{Y},\c{V}, \Sigma_1} = L_{\c{U},\c{V'}, I}$.
Second, for $z'\sim N_{k}(0,I_{k})$ we have $z= Wz' \sim N_{d}(0,WW^T)$; thus
\*[
    \E[\max_{v\in\c V}\abs{\pair{z}{v}}]
        & = \E[\max_{v\in\c V}\abs{\pair{z'}{W^T v}}].
\*]
Hence the bounds from \cref{thm:main-result-general-form} for $\Sigma_1$-FTPL on $(\c{Y},\c{V})$ and $I_k$-FTPL on $(\c{U},\c{V}')$ are identical.

\subsection{Proof of \cref{thm:matchings-theorem}}
\label{apx:odd-matching-proof}
\ThmOddMatching*

Let $M_j = \E[\max_{i\leq j} Z_i]$ where $Z_i$ are IID standard normal variables. Let $\psi_m = \sum_{j=1}^m M_{2j} - \frac{1}{2} M_{m+1} - \frac{3}{10}$ and let $\lambda_m = 2\sqrt{\log(31 m^2)}$. We will make use of the following commonly known identities for the standard normal distribution, which we state here for reference.
\begin{proposition}\label{prop:gaussian-tail-id}
    Let $\phi, \overline\Phi$ denote the standard normal density and complementary CDF respectively. Let $Z$ be standard normal. Then:
    \begin{enumerate}
        \item For all $x>0$,$\frac{x}{1+x^2} \leq  \frac{\overline\Phi(x)}{\phi(x)} \leq \frac{1}{x}$
        \item $\E[(Z-x)_+] = \phi(x) - x\overline\Phi(x)$
        \item $\Pr(\abs{Z} \leq 1) = 1- 2\overline\Phi(1)\geq 0.682$.
    \end{enumerate}
\end{proposition}

We will make use of the following properties of the sequence $M_j$.
\begin{proposition}
    \begin{enumerate}
        \item $M_j$ is non-decreasing in $j$.
        \item $M_2 = \frac{1}{\sqrt{\pi}}$, $M_3 = \frac{3}{2 \sqrt{\pi}}$, $M_4 = \frac{3}{\sqrt\pi} \del{\frac{1}{2}+\frac{\arcsin(1/3)}{\pi}}$.
        \item For all $j\geq 1$, $\frac{1}{\sqrt{\pi \log 2}}\sqrt{\log j} \leq M_j \leq \sqrt{2\log j}$. 
    \end{enumerate}
\end{proposition}    
The upper bound is standard. The lower bound was proved by \textcite{kamath2015bounds}.

\begin{lemma}\label{lem:psi-m-bounds}
    For all $m\geq 2$,
    \*[
    \frac{m \sqrt{\log m}}{2\sqrt{\pi \log 2}}
    \leq \psi_m 
    \leq m \sqrt{2\log(2m)} 
    \*]
\end{lemma}
\begin{proof}[Proof of \cref{lem:psi-m-bounds}]
    \*[
\psi_2 = M_2 + M_4 - M_3/2 - 0.3 \approx 0.87,
\*]
and, for $m\geq 3$,
\*[
 \psi_m 
    & = \sum_{j=1}^m M_{2j} - \frac{1}{2}M_{m+1} - \frac{3}{10}  \\
    & \geq \sum_{j=\ceil{m/2}}^{m-1} M_{2j} + M_{2m}/2 + (M_{2m}- M_{m+1})/2 + (M_2-0.3)\\
    & \geq (m-\ceil{m/2}+1/2) M_{m}  \\
    & \geq \frac{m \sqrt{\log m}}{2\sqrt{\pi \log 2}} 
\*]
where we have used that $M_j$ is always non-negative, $M_2>\frac{3}{10}$, $M_{2j}\geq M_m$ for $j\geq \ceil{m/2}$, and $M_{2m} \geq M_{m+1}$, and the lower bound on $M_j$ above.
A numerical check shows that the same inequality holds in the case $m=2$.

Similarly,
\*[
 \psi_m 
    & \leq \sum_{j=1}^m \sqrt{2\log(2j)}
    \leq m \sqrt{2\log(2m)}
\*]
\end{proof}

\begin{proof}[Proof of \cref{thm:matchings-theorem} part 1]
In part 2 of the theorem, a specific algorithm with regret $O(\sqrt{T \log m})$ is given, so the minimax regret is at most that rate. Here we show that the minimax regret is at least $\Omega(\sqrt{T \log m})$.
Taking $r_t = 0$ for all $t$, we can embed prediction with expert advice with $2m+1$ experts into this problem. The minimax regret for prediction with expert advice with $n = 2m+1$ experts is $\Theta(\sqrt{T \log m})$ (for a finite $n,T$ bound see \cite{negrea2021minimax}), so the minimax regret for this problem is at least that rate.
\end{proof}

\begin{proof}[Proof of \cref{thm:matchings-theorem} part 2]
    Without loss of generality we can assume that the payoffs $y_t$ arose through some choice of $u_t,r_t$. Our analysis will use such a decomposition, though the learner is not assumed to have access to it.

    Let $\tilde W = W - \frac{2}{n} \1_d\1_n^T$.
    Replacing $a^2 W W^T+b^2 I$ with $a^2 \tilde W \tilde W^T+b^2 I$ has no effect on the regret (it modifies the perturbation along the direction of the constant function) so we redefine $\Lambda$ as $\Lambda(a,b) = a^2 \tilde W \tilde W^T+b^2 I$. 
    For a matching $x$ on $K_n$ let $\alpha(x)$ denote the unique vertex of $K_n$ that is not matched under $x$.
    Every matching has precisely $m$ edges, so $\pair{\1_d}{v}=m$ for all $v\in\c V$; that is, $\frac{1}{m}\1_d$ represents the constant function on $\c V$.

    For $u \in [0,1]^n$ and $r\in[0,\epsilon]^d$ let $y = Wu+r$ and let $\tilde y = y - \mu(u)\1_d$ where we set $\mu(u) = \frac{1}{m}\del{\sum_{i=1}^n u_i - \max_{i\leq n} u_i}$.
    Then 
    \*[
        \pair{\tilde y}{v} = \pair{Wu + r}{v} - \sum_{i=1}^n u_i +  \max_{i\leq n} u_i =\max_{i\leq n} u_i - u_{\alpha(v)}+ \pair{r}{v} \in [0, 1+\epsilon m].
    \*]
    Since $\tilde y_t$ differs from $y_t$ by a multiple of the constant function, then the regret against payoffs $\tilde y_t$ is the same as the regret against payoffs $y_t$, and the actions chosen by the learner are unaffected since addition of a constant function does not affect $\argmax$. We can therefore analyse the regret against payoffs $\tilde y_t$.

    Next, we apply \cref{thm:main-result-general-form} to $\c V$ and $\tilde{\c {Y}} = \{Wu+r- \mu(u)\1_d \colon u\in[0,1]^n, r\in[0,\epsilon]^d \}$, whose payoffs are bounded as shown above. For matchings $x,v$ we have:
    \*[
        \pair{x}{\Lambda(a,b) (x-v)}
            & = a^2\pair{\tilde W^T x}{\tilde W^T (x-v)} + b^2\abs{x\setminus v} \\
            & =  a^2\pair{\frac{1}{n}\1_n - e_{\alpha(x)}}{e_{\alpha(v)} - e_{\alpha(x)}} + b^2\abs{x\setminus v} \\
            & = a^2\delta_{\alpha(v) \neq \alpha(x)}+ b^2\abs{x\setminus v} \\
            & \geq 0.
    \*]
    Consequently, if $b>0$ then $\pair{x}{\Lambda(a,b)(x-v)}>0$ whenever $x\neq v$, so $L$ may be bounded by computing ratios corresponding to the constraints on $\lambda$ as below.

    To bound the perturbation maximum, let $z = a \tilde W \xi + b \zeta$ for $\xi$ an $n$-dimensional standard normal and $\zeta$ a $d$-dimensional standard normal, independent of one another. Then 
    \*[
        \pair{z}{v} = \frac{a}{n} \sum_{i=1}^n \xi_i - a\xi_{\alpha(v)} + b \pair{\zeta}{v}.   
    \*]
    So
    \*[
        \E[\max_{v\in\c V}\abs{\pair{z}{v} }]
            & \leq a \E\sbr{\max_{k\leq n}\abs{\xi_k - \frac{1}{n} \sum_{i=1}^n \xi_i}} + b\E\sbr{\max_{v\in\c V}\abs{\pair{\zeta}{v} }} \\
            & \leq a \sqrt{2 \log 2 n} + b\E\sbr{\max_{v\in\c V}\abs{\pair{\zeta}{v} }} 
    \*]
    where the first Gaussian maximum had $2n$ terms (including sign flips) with common variance $1-\frac{1}{n}$.
    To bound $\E\sbr{\max_{v\in\c V}\abs{\pair{\zeta}{v} }} $, let $G_i = \max_{e\ni i}\abs{\zeta_e}$ for each $i\leq n$, where the max is taken over edges containing $i$. Then $\E[G_i]\leq \sqrt{2\log (2 (n-1))} \leq  \sqrt{2\log (2n)}$. For the edge $e=\{i,j\}$ we have $\abs{\zeta_e} \leq \frac{G_i+G_j}{2}$. Thus
    \*[
        \abs{\pair{\zeta}{v} }
            & \leq \sum_{e\in E_n} \abs{\zeta_e} v_e\
            \leq \sum_{1\leq i < j \leq n} \frac{G_i+G_j}{2} v_{\{i,j\}}
    \*]
    Now, since each vertex appears in at most 1 edge of $v$, we have
    \*[
        \abs{\pair{\zeta}{v} }
            & \leq \sum_{e\in E_n} \abs{\zeta_e} v_e
             \leq \frac{1}{2}\sum_{i=1}^n G_i. 
    \*]
    Thus 
    \*[
        \E\sbr{\max_{v\in\c V}\abs{\pair{\zeta}{v} }} 
            & \leq \frac{1}{2}\E\sbr{\sum_{i=1}^n G_i} 
             \leq \frac{n}{2} \sqrt{2\log (2n)}
    \*]
    Putting this together,
    \*[
        \E[\max_{v\in\c V}\abs{\pair{z}{v} }]
            & \leq \del{a+\frac{bn}{2}} \sqrt{2 \log 2 n}
    \*]

    To bound the compatibility constant, consider two matchings $x\neq v$ and $Wu+r - \mu(u)\1_d =  \tilde y\in\tilde{\c{Y}}$. 
    \*[
        \pair{\tilde y}{x-v} = u_{\alpha(v)}-u_{\alpha(x)} + \pair{r}{x-v} \leq \delta_{\alpha(v)\neq \alpha(x)} +\epsilon \abs{x\setminus v}    
    \*]
    Thus
    \*[
        \frac{\pair{\tilde y}{x-v}}{ \pair{x}{\Lambda(a,b) (x-v)}}
            & \leq \begin{cases}
            \frac{1+\epsilon \abs{x\setminus v}    }{a^2+b^2 \abs{x\setminus v}} & \colon \alpha(x)\neq \alpha(v) \\
            \frac{\epsilon}{b^2} & \colon \alpha(x)= \alpha(v)
            \end{cases}.
    \*]
    Combined with $0\leq \pair{\tilde y}{x} \leq 1+\epsilon m$, if $a^2\geq 1$ and $b^2\geq \epsilon$, then $L_{\tilde{\c{Y}}, \c{V}, \Lambda(a,b)} \leq (1+\epsilon m)$.

    Applying \cref{thm:main-result-general-form}, and substituting $a=1$ and $b=\sqrt{\epsilon}$, we have that the regret of Gaussian FTPL with covariance $\Sigma = \frac{T}{2}( 1+\epsilon m)\Lambda(1,\sqrt{\epsilon})$ has
    \*[
    R_T
            & \leq \sqrt{2 T (1+\epsilon m)} \del{1+\frac{n\sqrt{\epsilon}}{2}} \sqrt{2 \log 2 n} \\
            & = \sqrt{2 T (1+\epsilon m)} \del{1+\frac{(2m+1)\sqrt{\epsilon}}{2}} \sqrt{2 \log (4m+2)}.
    \*]
    Finally, if $\epsilon \leq \frac{1}{m^2}$ and $m\geq 2$ then
    \*[
    R_T
            & \leq \frac{9}{4}\sqrt{6 T \log (4m+2)} \\
            & \leq 6\sqrt{T \log (4m+2)}.
    \*]
\end{proof}

\begin{proof}[Proof of \cref{thm:matchings-theorem} part 3]
    Fix three distinct vertices of $K_n$, say $k_L, k_R, k_0$. Let $C$ be any perfect matching of the remaining $n-3=2m-2$ vertices. Let $x_L = C\cup\{\{k_L,k_0\}\}$ and let $x_R = C\cup\{\{k_R,k_0\}\}$ and $S = x_L\cup x_R$. We have $x_L,x_R\in \c{V}$, $\alpha(x_L) = k_R$, $\alpha(x_R) = k_L$ and $\abs{S}=m+1$. Every vertex except $k_0$ is on exactly one edge in $S$, while $k_0$ is in exactly two edges in $S$.
    For $g\in\R^{E_n}$ and $i\in K_n$ let 
    \*[
        s_i(g) & = \max_{i\in e \in S} g_e 
        & h_i (g) & = \max_{i\in e \in E_n\setminus S} g_e. 
    \*]
    We will construct adversaries based on three types of rounds. Each type of round has a reward that is clearly in the assumed reward class.
    \begin{enumerate}
        \item Residual rounds: $y_t = \epsilon \1_S$, $\pair{y}{v} = \epsilon\abs{v\cap S}$. On these rounds, $x_L$ and $x_R$ are the only optimal matchings.
        \item Vertex rounds: $y_t = W(\1_n -e_{k})$ for $k$ either $k_L$ or $k_R$, $\pair{y}{v} = 2m - \delta_{\alpha(v)\neq k}$. On these rounds any matching that omits $k$ is optimal.
        \item Idle rounds: $y=0$. All actions have equivalent payoff.
    \end{enumerate}

    \begin{lemma}\label{lem:res-rounds-tv}
     For any predetermined scaling schedule, $\sigma_1,\dots, \sigma_T$, let $\c T \subseteq \{1,\dots, T\}$ and $\tau>0$ with $\sigma_s\geq \tau$ for all $s\in \c T$. If the adversary plays residual rounds for all $s\in \c T$ and idle rounds otherwise, then isotropic Gaussian linear FTPL with those scalings has
        \*[
        R_T =\E \sbr{ \sum_{s=1}^T \pair{y_s}{x_L-x_s}}=\E \sbr{ \sum_{s=1}^T \pair{y_s}{x_R-x_s}} \geq \min\del{\tau, \frac{\abs{\c T} \epsilon}{\lambda_m}} \psi_m,
    \*]
    where $x_s$ is the learner's action at time $s$.
    \end{lemma}

    \begin{proof}[Proof of \cref{lem:res-rounds-tv}] 
    Let $\lambda\geq 0$ and $z\~ N(0,I_d)$. Let $x_\lambda(z) = \argmax_{v\in\c V}\pair{\lambda\1_S +z}{v}$ and let $f(\lambda) =\E[\max_{v\in\c V}\pair{\lambda\1_S +z}{v}] $, and let $\Psi(\lambda) = m\lambda - f(\lambda)+f(0)$.
    Then $f$ is convex, differentiable, with $f'(\lambda) = \E[\abs{x_\lambda(z)\cap S}]$, and $\Psi$ is non-decreasing, concave, with $\Psi(0)=0$. These follow because
    $f$ is an average of maxima of affine functions, so it must be convex. For fixed $\lambda$ the maximiser is unique with probability 1, and the formula for the derivative of $f$ follows by differentiating under the expectation (which can be justified by dominated convergence). Since $f$ is convex, $f'$ is non-decreasing. Furthermore, the  formula for $f'$ makes it clear that $f'\leq m$.
    Now $\Psi'=m-f'$ so $\Psi$ is non-decreasing and concave, and it is immediate that $\Psi(0)=0$. 
    We also have $\Psi(\lambda) = \E[\max_{v\in \c V} \pair{z}{v}] -  \E[\max_{v\in \c V} \del{\pair{z}{v} - \lambda \abs{v\setminus S}}]$. This follows since $\pair{\1_S}{v} = \abs{v\cap S} = m-\abs{v\setminus S}$.      
        
    Idle rounds don't affect the cumulative rewards, action distributions, or regrets so without loss of generality, reenumerating the rounds and selecting the appropriate subsequence of scalings, $T=\abs{\c T}$ and $\sigma_s \geq \tau$ for all $s$. 
    If the adversary plays residual rounds for the first $T$ rounds then the cumulative payoff function up to round $s-1$ for $s\leq T+1$ is $(s-1) \epsilon \1_S$. So the action played at time $s$ is distributed as $x_{(s-1)\epsilon/\sigma_s}(z)$ and has 
    \*[
        \E[\pair{y_s}{x_{(s-1)\epsilon/\sigma_s}(z)}] 
            & =\E[\pair{\epsilon \1_S}{x_{(s-1)\epsilon/\sigma_s}(z)}] = \epsilon f'(\epsilon(s-1)/\sigma_s).
    \*]
    Then
    \*[
    R_T 
        &= \sum_{s=1}^T (\epsilon m - \E[\pair{y_s} { x_{(s-1)\epsilon/\sigma_s}(z)}])\\
        & = \epsilon \sum_{s=1}^T ( m - f'(\epsilon(s-1)/\sigma_s)). 
    \*]
    Since $f$ is convex, $f'$ is non-decreasing, and hence:
    \*[
    R_T 
        &\geq \epsilon \sum_{s=1}^T ( m - f'(\epsilon(s-1)/\tau)). 
    \*] 
    This is a left Riemann sum, with partition size $\epsilon/\tau$, of a non-negative, non-increasing function. Hence it can be bounded below by the integral it is a Riemann sum for. Thus
    \*[
    R_T 
        &\geq \tau\Psi(T\epsilon /\tau) -\tau \Psi(0) = \tau\Psi(T\epsilon /\tau).
    \*]
    
    Now, we lower bound $\Psi(\lambda)$ for $\lambda \geq \lambda_m$. Since $\Psi$ is non-decreasing it is sufficient to bound $\Psi(\lambda_m)$. 
    We start by bounding $\E[\max_{v\in\c V}\pair{z}{v}]$ below. To bound this below it is sufficient to give a matching as a function of $z$ that attains the lower bound in expectation. Using that $z$ is IID across edges one can construct a greedy matching that (at each step in developing the matching) takes the vertex of lowest index, $i$ and matches it to the unmatched vertex $j$ with largest value of $z_{\{i,j\}}$. The $z$ entry for a given edge is considered in at most one phase of the greedy procedure thus the $z$ values considered in a given phase are conditionally IID standard Gaussian given the previous phases. At phase $\ell$ we contribute the maximum of $n-1-2(\ell-1)$ IID Gaussian random variables to $\pair{z}{x_{\mathrm{greedy}}}$ where $x_{\mathrm{greedy}}$ is the greedy matching. So 
    $\E[\max_{v\in\c V}\pair{z}{v}] \geq \E[\pair{z}{x_{\mathrm{greedy}}}]= \sum_{\ell=1}^{m} M_{2m-2\ell+2} = \sum_{\ell=1}^{m} M_{2\ell}$.

    Let $\gamma_e = z_e - \lambda \delta_{e\not\in S}$ and let $\Gamma_i = \max_{e\ni i} \gamma_e = \max(h_i(z)-\lambda, s_i(z))$. It remains to bound $\E[\max_{v\in \c V} \del{\pair{z}{v} - \lambda \abs{v\setminus S}}] = \E[\max_{v\in \c V} \del{\pair{\gamma}{v}}]$ above.
    First, using $\gamma_{\{i,j\}} \leq \frac{\Gamma_i +\Gamma_j}{2}$, and that a vertex appears in at most one edge of a matching, we have that for all $v\in\c V$, taking $\lambda =\lambda_m$:
    \*[
        \pair{\gamma}{v} 
        & \leq \frac{1}{2} \sum_{i\neq \alpha(v)} \Gamma_i \\
        & \leq \frac{1}{2} \sum_{i\in K_n} \Gamma_i -\frac{1}{2}\min_{k\in K_n} \Gamma_k \\
        & \leq \frac{1}{2} \sum_{i\in K_n} s_i(z) + \frac{1}{2} \sum_{i\in K_n} (h_i(z) - s_i(z) -\lambda_m)_+  + \frac{1}{2}\max_{k\in K_n} (-s_k) 
    \*]
    Among the $s_i(z)$, only $s_{k_0}$ has non-zero mean, so $\E[\sum_{i\in K_n} s_i(z)] = \E[s_{k_0}(z)] = M_2$.

    For each $i\in K_n$ $i$ has at least one $S$-neighbour, $j_i$. Then 
    \*[
         \sum_{i\in K_n} (h_i(z) - s_i(z) -\lambda_m)_+ 
         \leq \sum_{i\in K_n} \ \sum_{k\colon \{i,k\}\not\in S} (z_{\{i,k\}} - z_{\{i,j_i\}} -\lambda_m)_+ 
    \*]
    This is $n(n-1)-2(m+1) = 4m^2-2$ terms, each with mean bounded by $2\sqrt{2} \phi(\lambda_m /\sqrt 2)/ \lambda_m^2$, by \cref{prop:gaussian-tail-id}.
    Plugging in the value of $\lambda_m$ and using $m\geq 2$ we have 
    \*[
        \E\sbr{\sum_{i\in K_n} (h_i(z) - s_i(z) -\lambda_m)_+ }
            & \leq (4m^2-2) 2\sqrt{2} \phi(\lambda_m /\sqrt 2)/ \lambda_m^2 \\
            & \leq \frac{8 \sqrt{2} m^2 e^{-\log(31 m^2)}}{4 \log (31 m^2)\sqrt{2\pi}} \\ 
            & \leq \frac{2}{31\sqrt{\pi} \log(124)}\\
            & \leq 0.008
    \*]
    where the last inequality is a numerical evaluation.
    For the final term
    \*[
        \E[\max_{k\in K_n} (-s_k)]
            & \leq \E[\max_{e\in S} (-z_e)] \\
            & = M_{m+1}.
    \*]    
    Putting these together, and using the value of $M_2$ yields:
    \*[
    \Psi(\lambda_m)
        \geq \sum_{\ell=1}^{m} M_{2\ell} - \frac{1}{2} M_{m+1} - \frac{1}{2} M_2 - 0.004
        \geq \sum_{\ell=1}^{m} M_{2\ell} - \frac{1}{2} M_{m+1} - 0.3 =\psi_m
    \*]
    Thus, for $T\geq \frac{\tau}{\epsilon}\lambda_m$ we have $R_T \geq \tau \psi_m$.

    Finally, since $\Psi$ is concave, for $T\leq \tau\lambda_m/\epsilon$ write $T = u\tau\lambda_m/\epsilon+(1-u)0$ for $u\in[0,1]$. By concavity
\*[
    R_T \geq \tau \Psi(u \lambda_m) \geq u \tau \Psi(\lambda_m) \geq \frac{T \epsilon}{\lambda_m}  \psi_m 
\*]
    \end{proof}

\begin{lemma}\label{lem:lockin}
If $\lambda>0$ and $g\in\R^d$ such that $ 
\lambda>h_i(g)-g_{\{i,j\}}$ for every $(i,j)$ with $\{i,j\}\in S$, then $x_L$ is the unique maximiser of $\pair{\lambda\1_S+g}{v}$ over $\cbr{v\in\c V:\alpha(v)=k_R}$, and $x_R$ is the unique maximiser over $\cbr{v\in\c V:\alpha(v)=k_L}$. 
For $z\sim N(0,I_d)$ this holds at $g=z$ for $\lambda\geq \lambda_m$ with probability at least $0.98$.
\end{lemma}
\begin{proof}
Consider $v\ne x_L$ with $\alpha(v)=k_R$. Then $\{k_R,k_0\}\notin v$, so $v\cap S\subseteq x_L$, so every edge in $v\setminus x_L$ is not in $S$, and $\pair{\1_S}{v}=m-\abs{x_L\setminus v}$. Both $v$ and $x_L$ cover every vertex except $k_R$, so their symmetric difference, $v\triangle x_L$, is a disjoint union of even length cycles since every vertex has degree $0$ or $2$ under the edge set $v\triangle x_L$, each non-isolated vertex in the symmetric difference graph has exactly one edge from $v$ and one edge from $x_L$. Let $U$ be the collection of non-isolated vertices in the symmetric difference graph. 
Denoting by $\ell_L(i)$ the partner of $i$ in $x_L$, we have
\*[
g_e&=\tfrac12\del{g_{i\ell_L(i)}+g_{j\ell_L(j)}} && \text{for } e=\{i,j\}\in x_L\setminus v,\\
g_e&\le\tfrac12(h_i(g)+h_j(g)) && \text{for } e=\{i,j\}\in v\setminus x_L .
\*]
So, using that $\abs{x_L\setminus v} = \abs{v\setminus x_L} = \abs{v\triangle x_L}/2$
\*[
\pair{\lambda\1_S+g}{x_L-v}
    & = \lambda\abs{x_L\setminus v}+\sum_{e\in x_L\setminus v}g_e-\sum_{e\in v\setminus x_L}g_e\ \\
    & \geq \tfrac12\sum_{i\in U}\del{\lambda+g_{i\ell_L(i)}-h_i(g)}\ >\ 0 .
\*]
The argument for $x_R$ is the same.

For each $i\in K_n$ and each $j$ with $\{i,j\}\in S$, applying a union bound over the (at most $2m-1$) edges in $S^c$ incident with $i$ gives
\*[
\Pr\del{h_i(z)-z_{\{i,j\}}\geq\lambda_m}
    & \leq (2m-1)\,\overline\Phi(\lambda_m / \sqrt{2}) \\
    & \leq \sqrt{2}(2m-1)\,\frac{\phi(\lambda_m / \sqrt{2})}{\lambda_m} \\
    & = \frac{\sqrt{2}(2m-1) e^{-\log(31m^2)}}{2\sqrt{2\pi \log(31 m^2)}} \\
    & = \frac{2m-1}{62m^2\sqrt{\pi \log(31 m^2)}}
\*]
Taking a further union bound over all $2(m+1)$ such $i,j$ pairs, and using that the resulting bound is largest at $m=2$
\*[
\Pr\del{(\exists i,j \ : \{i,j\} \in S)[h_i(z)-z_{\{i,j\}}\geq\lambda_m]}
    & \leq \frac{2(m+1)(2m-1)}{62 m^2\sqrt{\pi \log(31 m^2)}} \\
    & \leq  \frac{9}{124\sqrt{\pi \log(124)}} \\
    & \leq 0.02
\*]
\end{proof}

\begin{lemma}\label{lem:seesaw}
Let $T_0\in\N$. Suppose that the cumulative payoff function at time $t\geq T_0$ is $G_{t-1}=\epsilon T_0\1_S+WP_{t-1}$ for some $P_{t-1}\in\R^n$, and that $\epsilon T_0/\sigma_t\ge\lambda_m$. For each $k\in K_n$ let
\*[
Q_{t,k}:=\max_{v:\,\alpha(v)=k}\del{\epsilon T_0\abs{v\cap S}+\sigma_t\pair{z_t}{v}},\qquad D_t:=Q_{t,k_L}-Q_{t,k_R}.
\*]
where $z_t\~N(0,I_d)$.
Then:
\begin{enumerate}
\item For $x_t = \argmax_{v\in \c V} \pair{G_{t-1}+\sigma_t z_t}{v}$, $\alpha(x_t)$ maximises $Q_{t,k}-P_{t-1,k}$ over vertices $k$;
\item $D_t$ has a continuous distribution that is symmetric about $0$;
\item $\Pr(\abs{D_t}\le u)\ge 1-2\overline\Phi\del{\frac{u}{\sqrt{2\sigma^2_t}}}-0.02$ for all $u\ge0$.
\end{enumerate}
\end{lemma}
\begin{proof}
1. 
\*[
    \pair{G_{t-1}+\sigma_t z_t}{v}=\sum_iP_{t-1,i}-P_{t-1,\alpha(v)}+\epsilon T_0 \abs{v\cap S}+\sigma_t\pair{z_t}{v}
\*]
One can maximise this in two steps. First for fixed $k$ we can optimise over $\{v:\,\alpha(v)=k\}$. This contingent maximiser is also the maximiser of $Q_{t,k}$ since $\sum_iP_{t-1,i}-P_{t-1,k}$ is constant over those classes. So
\*[
    \max_{v\in\c V}\pair{G_{t-1}+\sigma_t z_t}{v}
    & = \max_{k\in K_n} \del{\sum_iP_{t-1,i}-P_{t-1,k}+Q_{t,k}}.
\*]
Thus $\alpha(x_t)$ maximises $Q_{t,k}-P_{t-1,k}$ over $k$.

2. Symmetry is immediate from the symmetry of the construction with respect to swapping $L$ and $R$. $D_t$ is continuous since it equals one of finitely many continuous random variables, each a non-degenerate Gaussian.

3. Consider the event, $A_t= 
(\forall i,j \colon \{i,j\}\in S)[\lambda>h_i(z_t)-z_{t,\{i,j\}}]$, for $\lambda =\epsilon T_0/\sigma_t \geq \lambda_m$. Applying \cref{lem:lockin} with $z=z_t$,
\*[
D_t=\sigma_t\pair{z_t}{x_R-x_L}=\sigma_t\del{z_{t,\{k_R,k_0\}}-z_{t,\{k_L,k_0\}}} = X\ \sim\ N(0,2\sigma^2_t) .
\*]

Now 
\*[
    \Pr(\abs{D_t}> u) 
        &\leq \Pr(\abs{D_t}>u, A_t) + \Pr(A^c_t) \\
        & \leq \Pr(\abs{D_t}>u, A_t) +0.02\\
        & = \Pr(\abs{X}>u, A) +0.02\\
        & \leq 2\overline \Phi(u/\sqrt{2\sigma^2_t}) + 0.02.
\*]
The stated bound follows by taking complements.
\end{proof}
    
The standing assumptions on $T, \epsilon, m$ along with \cref{lem:psi-m-bounds} ensure that $T \ge \frac{125\sqrt{\log m}}{\epsilon^2 m} \ge 125m^3\sqrt{\log m}$. From this, we have
\begin{itemize}
    \item $T\geq 832$, and $T\geq 100 \psi_m$ (using \cref{lem:psi-m-bounds}), and
    \item $T\geq \frac{(\lambda_m+1)^2}{\epsilon^2 \psi_m}$, since $\frac{(\lambda_m+1)^2}{\log m} \leq \del{\frac{1}{\sqrt{\log m}} + 2\sqrt{\frac{\log(31)}{{\log m}}+2} }^2$ is decreasing in $m$ and bounded by 42. So $\frac{(\lambda_m+1)^2}{\epsilon^2 \psi_m} \leq \frac{42 \log(m)}{\epsilon^2 \psi_m} \leq \frac{42 \log(m)}{\epsilon^2} \frac{2\sqrt{\pi \log 2}}{m \sqrt{\log m}} \leq \frac{125 \sqrt{\log m}}{\epsilon^2 m}$ (using \cref{lem:psi-m-bounds}). 
\end{itemize}

        Let $0< \alpha < 1/2$, let $\tau = \alpha \sqrt{T/\psi_m}$, and let $\c T = \{s\leq T \ : \sigma_s \geq \tau\}$. Either $\abs{\c T} \geq T/2$ or $\abs{\c T} < T/2$.
        If $\abs{\c T} \geq T/2$ then, by \cref{lem:res-rounds-tv}, if the adversary plays residual rounds on $\c T$ and idle rounds otherwise, using $(\lambda_m+1)/\epsilon \leq \sqrt{T\psi_m}$, we have
        \*[
            R_T 
                & \geq \min\del{\tau, \frac{T \epsilon}{2 \lambda_m}} \psi_m \\
                & =\min\del{\alpha \sqrt{\frac{T}{\psi_m}}, \frac{T \epsilon}{2 \lambda_m}} \psi_m \\
                & \geq \alpha \sqrt{T\psi_m}.
        \*]
        Otherwise $\abs{\c T} < T/2$. In this case let $T_0 = \ceil{\lambda_m \tau / \epsilon}$ and $\kappa =\ceil{\sqrt{2} \tau}$. 
        In this case, we construct $2\kappa$ possible adversaries and lower bound the average of the regrets they impose. 
        Let $\c T'_1 = \{s\in \c T^c \colon T_0+\kappa < s \leq T\}$. If $\abs{\c T'_1}$ is even then $\c T_1=\c T_1'$, and otherwise $\c T_1 = \c T_1' \setminus\{\max \c T'_1\}$.
        For each $h\in H= \{-\kappa, -\kappa+1, \dots, \kappa-1\}$ we construct an adversary indexed by $h$ according to the following play pattern (``the phases'', in order):
        \begin{enumerate}
        \item $T_0$ residual rounds;
        \item $\kappa$ rounds: the first $\abs h$ are vertex rounds with $k=k_L$ if $h>0$ ($k=k_R$ if $h<0$), the rest are idle rounds;
        \item For $s\in \c T_1$ the adversary alternates on consecutive pairs of rounds, between a vertex round with $k=k_L$ (on ``odd rounds'') followed by a vertex round with $k=k_R$ (``on even rounds'');
        \item all other rounds idle rounds.
        \end{enumerate}
        where in 3. even and odd are relative to their position in $\c T_1$.
        The third phase contains at least $(T/2 - T_0 -\kappa-1)/2$ pairs of odd and even rounds. Idle rounds change none of $G$, the regret, or the actions played on other rounds. 
        
        Fix an adversary index $h$. For $t$ an odd or even round in the third phase, let $P_t$ denote the cumulative vertex-level rewards after $t$ rounds. Then, in the third phase, $P_{t-1,k_R} - P_{t-1,k_L} = h$ for odd rounds and  $P_{t-1,k_R} - P_{t-1,k_L} = h+1$ for even rounds. 
        
        The best comparator at the end of the game is $x_R$ for $h\geq 0$ and is $x_L$ for $h< 0$. In the first phase it accumulates the optimal rewards. In the second phase it accumulates $2m\abs{h}$ rewards. In the third phase it accumulates maximal reward on either odd or even rounds and maximal per-round reward possible on these rounds ($2m$) minus $1$ on even or odd rounds (respectively). 
        The learner's deficit relative to this comparator in the first and second phases is non-negative on every round. On a pair of consecutive odd and even rounds in the third phase, $t_o< t_e$, the learner leaves $k_L$ unmatched in round $t_o$ only if $D_{t_o} \geq -h$ and the learner leaves $k_R$ unmatched in round $t_e$ only if $D_{t_e} \leq -h-1$. Any other choices would yield a shortfall of $1$ relative to the maximum per-round reward achievable in this phase ($2m$).

        Every $D_t$ in phase 3 has a continuous law, with distribution function $F_t$ symmetric about $0$ not depending on $h$ (since $Q_{t,k}$ is $h$-free and the $z$s are IID standard normal, see \cref{lem:seesaw}). So the learner's expected shortfall relative to the maximum per-round reward in phase 3 is at least $F_{t_o}(-h)+\del{1-F_{t_e}(-h-1)}$, while the comparator loses exactly $1$, and the deficit on this pair of rounds is at least
        \*[
        \sum_{s=t_o}^{t_e} (\E[\pair{y_s} {x^*_h}] -\E[\pair{y_s} {x_s}(z)]) 
            \geq \del{F_{t_o}(-h)-F_{t_e}(-h-1)}.
        \*]
        For $t$ an odd or even round in the third phase, using $\epsilon T_0 /\sigma_t \geq \lambda_m$ and $G_{t-1} = \epsilon T_0 \1_S + WP_{t-1}$, and applying \cref{lem:seesaw} we have
        \*[
            \Pr(\abs{D_t}>\kappa)
            \leq 2\overline \Phi\del{\frac{\kappa}{\sqrt{2} \sigma_t}} +0.02 
            \leq 2\overline \Phi\del{1} +0.02.
        \*]
        Summing between consecutive odd-even pairs, then averaging over $h\in H$ and using that the sum of CDF differences telescopes and that each $D_t$ is symmetric, the average deficit on a pair of odd and even rounds is at least
        \*[
        & \frac{1}{2\kappa} \sum_{h\in H}\sum_{s=t_o}^{t_e} (\E[\pair{y_s} {x^*_h}] -\E[\pair{y_s} {x_s}(z)])\\
            & \geq \frac{1}{2\kappa} \sum_{h\in H} \del{F_{t_o}(-h)-F_{t_e}(-h-1)}\ \\
            & = \frac{1}{2\kappa}\del{F_{t_o}(\kappa)-F_{t_e}(-\kappa)}\\
            & = \frac{1}{2\kappa}\del{1-\Pr(D_{t_o}>\kappa)-\Pr(D_{t_e}>\kappa)} \\
            & \ge\ \frac{1}{2\kappa}\del{1-2\overline\Phi(1)-0.02}\ \\
            & \ge\ \frac{0.331}{\kappa},
        \*]
        Summing these averages over all rounds in the first two phases, which gives a non-negative contribution, and over all pairs of odd-even rounds in the third phase, and switching the order of the sum over time and the average, we have
        \*[
                \frac{1}{2\kappa} \sum_{h\in H}R_T^h\geq \frac{0.331\cdot (T/2 - T_0 -\kappa-1)}{2\kappa},
        \*]        
        where $R^h_T$ denotes the regret against the adversary with index $h$ at time $T$.
        Since this inequality holds for the average of $h\in H$ there must be an $h_*$ where this inequality holds for the adversary with index $h_*$. For the adversary with index $h_*$
        \*[
                R_T^{h_*}\geq \frac{0.331\cdot (T/2 - T_0 -\kappa-1)}{2\kappa}.
        \*]

        From $T\geq 100\psi_m$ we have $\kappa\leq (\sqrt{2}\alpha+1/10)\sqrt{T/\psi_m}$.
        We also have, $T_0+\kappa+1 \leq \tau (\sqrt{2} +\lambda_m/\epsilon )+3 \leq \alpha T +3$ (using $\epsilon<1/\sqrt{2}$), $(\lambda_m+1)/\epsilon \leq \sqrt{T\psi_m}$, and $T\geq 832$, so $3\leq 0.004 T$. Putting these together,
        \*[
        R_T^{h_*}\ 
            & \geq \frac{ T \cdot 0.331 (0.496-\alpha)}{2\sqrt{T/\psi_m}(\sqrt{2}\alpha +0.1) } \\
            & \geq \frac{0.331 (0.496-\alpha)}{2(\sqrt{2}\alpha +0.1) } \sqrt{T\psi_m}.
        \*]
        Maximising the value of the min of the two cases over $\alpha$, $\max_{\alpha} \min\del{\alpha, \frac{0.331 (0.496-\alpha)}{2(\sqrt{2}\alpha +0.1) }}$, taking $\alpha\approx 0.16$, gives a bound of
        \*[
            R_T\geq 0.16 \sqrt{T\psi_m}.
        \*] 
        Combining this with \cref{lem:psi-m-bounds} with further numerical evaluation, we have:
        \*[
        R_T \geq \frac{1}{11}\sqrt{T m \sqrt{\log(m)}}.
        \*]
\end{proof}
\subsection{Worst-case guarantees of separation-based analyses}\label{apdx:separation-bounds}
This appendix compares worst-case guarantees, not algorithms. We compare some prior work's FTPL bounds for dependent perturbations that apply to adversarial rewards on the instance of \cref{sec:odd-matchings}. In each case, we take the most favourable choice of its free parameters, including non-linear embeddings, for which FTPL may not be efficient. Restricting to linear embeddings would only increase the best guarantee available from each. The comparison shows that the rate of \cref{thm:matchings-theorem} is not available from either prior analysis.

Both bounds below are stated for loss range per round of 1, $\sup_{y\in\c Y} \max_{x,v\in\c V} \pair{y}{x-v} = 1$. For a larger range they scale up proportionally. On the matchings instance, the range is actually $(1+m\epsilon)$, but the difference does not affect the rates. Shifting all losses in a round by the same amount has no effect on the regret nor on either algorithm.

\textcite[Theorem~2.5]{dudik2020oracle} perturb action $x$ by $\pair{\alpha}{\Gamma_x}$, with $\alpha\~\mathrm{Unif}[0,1/\eta]^{\otimes K}$ and a $\Gamma\in[0,1]^{\abs{\c V}\times K}$ such that the rows of $\Gamma$ are distinct, and any two distinct entries of a column of $\Gamma$ differ by at least $\delta$ (a condition they call ``$\delta$-admissibility''). Their bound on the regret is at least $2\sqrt{2(1+\delta)}\,K\sqrt T/\delta\ge2\sqrt2\,K\sqrt T/\delta$. Each column takes at most $\floor{1/\delta}+1$ values and the rows are distinct, so $\delta$-admissibility requires $K$ large enough so that $\abs{\c V}\le(1+1/\delta)^K$. Since $\delta\log(1+1/\delta)\le\log2$ for $\delta\in(0,1]$, $K/\delta\ge\log_2\abs{\c V}$, and the bound is at least $2\sqrt2\,\sqrt T\log_2\abs{\c V}$. 

\textcite[Theorem~1]{block2025small} perturb by a Gaussian process with covariance $\pair{f_x}{f_v}_{L^2(\mu)}$, for $[-1,1]$-valued features $f_v$ and a probability measure $\mu$. They bound the regret as
\*[
    R_T \leq 1+16\sqrt{B\log(2T\abs{\c V})L^*_T}/\rho+64B\log(2T\abs{\c V})/\rho^2,
\*] 
where, as in their Section~2.1, the losses are non-negative and at most $B$, $L^*_T$ is the smallest cumulative loss at time $T$, and $\rho=\min_{x\ne v}\norm{f_x-f_v}_{L^2(\mu)}$. Tuned for worst-case losses at most $B$, only $L^*_T\le BT$ can be guaranteed, so the bound gives at least $16B\sqrt{T\log(2T\abs{\c V})}/\rho$. Since $\norm{f_v}_{L^2(\mu)}\le1$, we have 
\*[
\abs{\c V}(\abs{\c V}-1)\rho^2 \leq \sum_{x,v\in\c V}\norm{f_x-f_v}^2=2 \abs{\c V} \sum_v\norm{f_v}^2-2\norm{\textstyle\sum_vf_v}^2\le2 \abs{\c V} ^2.
\*]
Thus, $\rho^2\le2\abs{\c V}/(\abs{\c V}-1)\le4$; with $B\ge1$ the guarantee is at least $8\sqrt{T\log(2T\abs{\c V})}$. 

For the instance of \cref{sec:odd-matchings}, $\abs{\c V}=(2m+1)!!\ge2^m\,m!$, so $\log \abs{\c V}\ge m\log(2m/e)$, and thus both of these bounds are $\mathrm{poly}(m)$ worse than the application of \cref{thm:main-result-general-form} in \cref{thm:matchings-theorem}, for $m,T$ sufficiently large.

\section{Random embeddings and random action sets}
\label{apdx:overlap}

\paragraph{Balanced-support reduction.} Let $\mathrm{MSet}(d,m) = \cbr{v\in\{0,1\}^d \ : \ \pair{\1}{v}=m}$. Then any $\c{V}\subseteq \{0,1\}^d$ with $m=\max_{v\in\c V}\pair{\1}{v}$ can be embedded into $\mathrm{MSet}(d+m,m)$ by padding it with enough $1$s:
\*[
    \tilde {\c{V} }= \{v\in \{0,1\}^{d+m} \ : \ v_{1:d}\in\c{V},\ \pair{\1}{v} = m,\ i\leq j \implies v_{d+i}\geq v_{d+j}\}.
\*]
This is easily encoded with a linear constraint. The corresponding reward vectors can be padded with $0$s, yielding a ``balanced'' representation for the same decision problem. For \cref{thm:random-embedding} we therefore assume actions in $\c{V}$ have a balanced number of $1$s without loss of generality, since the results in this section do not assume an efficient linear optimisation oracle will exist or hope to preserve one if it does.

\begin{lemma}
\label{lem:overlap}
Let $\c V\subseteq\mathrm{MSet}(d,m)$ and let $c\in(0,1]$ be such that $\pair{x}{v}\le(1-c)m$ for all $x\neq v\in\c V$. Suppose the payoffs $\pair{y}{v}$ are bounded over $y\in\c Y$, $v\in\c V$, and that $\pair{y}{x}\pair{y}{x-v}\le B$ for all $y\in\c Y$ and $x,v\in\c V$. Then $L_{\c Y,\c V,I}\le B/(cm)$, and Gaussian FTPL with $\Sigma=\frac{TB}{2cm}I$ has
\*[
    R_T\le 2\sqrt{\frac{B}{c}\,T\log(2\abs{\c V})}.
\*]
\end{lemma}

\begin{proof}
For distinct $x,v\in\c V$ the right-hand side of the constraint in the definition of $L$ has $\pair{x}{x}-\pair{x}{v}=m-\pair{x}{v}\ge cm>0$, and the left-hand-side has  $\pair{y}{x}^2-\pair{y}{x}\pair{y}{v}=\pair{y}{x}\pair{y}{x-v}\le B$, so $L_{\c Y,\c V,I}\le \bar L_1:=B/(cm)$. 
For $\Sigma=\alpha I$, the first bound of \cref{thm:main-result-general-form} and the scalings $L_{\c Y,\c V,\alpha I}=L_{\c Y,\c V,I}/\alpha$ and $\E\max_{v}\abs{\pair{z}{v}}=\sqrt\alpha\,\E\max_{v}\abs{\pair{w}{v}}$, with $w\sim N_{d}(0,I)$, give 
\*[
R_T\le\del{\sqrt\alpha+\tfrac12 T\bar L_1/\sqrt\alpha}\E\max_{v}\abs{\pair{w}{v}}.\*] 
Taking $\alpha=\tfrac12T\bar L_1$ gives $R_T\le\sqrt{2T\bar L_1}\,\E\max_{v}\abs{\pair{w}{v}}$. Each $\pair{w}{v}$ has variance $\norm{v}^2=m$, so the Gaussian maximal inequality over the $2\abs{\c V}$ variables $\pm\pair{w}{v}$ gives $\E\max_{v}\abs{\pair{w}{v}}\le\sqrt{2m\log(2\abs{\c V})}$, and hence 
\*[
    R_T\le\sqrt{2TB/(cm)}\sqrt{2m\log(2\abs{\c V})}=2\sqrt{(B/c)\,T\log(2\abs{\c V})}.
\*]
\end{proof}

\ThmRandomEmbedding*
\begin{proof}[Proof of \cref{thm:random-embedding}]
Write $\ell=\log(ed/m)$, so that $\log\abs{\c V}\le\log\binom dm\le m\ell$, and recall the hypothesis $k\ge2+8\ell$.

For each $x\in\c V$ let $w^L_x\~\mathrm{Ber}(1/2)^{\otimes km}$, independently across $x\in\c{V}$, and let $w^R_x=\1-w^L_x$, and let $\phi_w(x)=(x,w^L_x,w^R_x)\in\{0,1\}^{d+2km}$. Every $\phi_w(x)$ has exactly $m+km=(k+1)m$ ones, so $\phi_w(\c V)\subseteq\mathrm{MSet}(d+2km,(k+1)m)$, and $\phi_w$ is injective because the first $d$ coordinates of its output identify its input.

For $y\in\c Y$ the embedded reward $\psi(y)=(y,0)\in\R^{d+2km}$ gives the embedded action $\phi_w(x)$ the payoff $\pair{y}{x}\in[0,1]$. Thus regret on the embedded problem is always equal to regret on the original problem. Furthermore, for embedded actions $u_i=\phi_w(x_i)$ we have $\pair{(y,0)}{u_1}\pair{(y,0)}{u_1-u_2}\le1$. Therefore,  we can apply \cref{lem:overlap} to $\c Y\times\{0\}^{2km}$ with $B=1$.

For distinct $x_1,x_2\in\c V$, each coordinate $j\le km$ on which $w^L_{x_1}$ and $w^L_{x_2}$ agree contributes $1$ to exactly one of $\pair{w^L_{x_1}}{w^L_{x_2}}$ and $\pair{w^R_{x_1}}{w^R_{x_2}}$, and each coordinate on which they disagree contributes to neither. Hence
\*[
    \pair{\phi_w(x_1)}{\phi_w(x_2)}=\pair{x_1}{x_2}+\frac{km}{2}+\frac12\sum_{j=1}^{km}Z_j^{x_1x_2},
\*]
where $Z_j^{x_1x_2}=2\cdot\one_{[w^L_{x_1,j}=w^L_{x_2,j}]}-1$ are independent Rademacher variables. Each sum $\sum_jZ_j^{x_1x_2}$ is $km$-sub-Gaussian, so the maximal inequality over the fewer than $\abs{\c V}^2$ pairs gives $\E\max_{x_1\ne x_2}\sum_jZ_j^{x_1x_2}\le\sqrt{2km\log\abs{\c V}^2}\le2m\sqrt{k\ell}$. Using $\pair{x_1}{x_2}\le m$,
\*[
    \E\sbr{\max_{x_1\ne x_2\in\c V}\frac{\pair{\phi_w(x_1)}{\phi_w(x_2)}}{(k+1)m}}
    \le\frac{m+km/2+m\sqrt{k\ell}}{(k+1)m}
    =\frac12+\frac{\frac12+\sqrt{k\ell}}{k+1}
    \le\frac78,
\*]
where the last step uses $\ell\le(k-2)/8$ and $\sqrt{k(k-2)/8}\le(3k-1)/8$ (squaring, this is $0\le k^2+10k+1$), so that $\tfrac12+\sqrt{k\ell}\le\tfrac38(k+1)$. Finally, there must be a realisation of the randomness in $w$ such that the maximum on that instance is at most the expected value of the maximum. Thus, there is $w_0$ with $\pair{\phi_{w_0}(x_1)}{\phi_{w_0}(x_2)}\le(1-\tfrac18)(k+1)m$ for all distinct $x_1,x_2\in\c V$.
Hence \cref{lem:overlap} applies to $\phi_{w_0}(\c V)\subseteq\mathrm{MSet}(d+2km,(k+1)m)$ and $\psi(\c Y)$ with $c=\tfrac18$ and $B=1$, giving $\Sigma=\frac{4T}{(k+1)m}I$ and $R_T\le2\sqrt{8T\log(2\abs{\c V})}=4\sqrt{2T\log(2\abs{\c V})}$.

\end{proof}

\CorRandomActionSets*
\begin{proof}[Proof of \cref{cor:random-action-sets}]
Let $x,v$ be independent and uniform on $\mathrm{MSet}(d,m)$, and let $t=\lceil(1-c)m\rceil$. Then $\abs{x\cap v}\ge t$ if and only if some $t$-subset $S$ of the support of $x$ is contained in the support of $v$. For a fixed $S$ of size $t$,
\*[
    \Pr(S\subseteq v)=\frac{\binom{d-t}{m-t}}{\binom dm}=\prod_{i=0}^{t-1}\frac{m-i}{d-i}\le\del{\frac md}^t\le\del{\frac md}^{(1-c)m}.
\*]
 For a fixed $x$, there are $\binom mt\le 2^m$ such subsets, so $\Pr(\abs{x\cap v}\ge(1-c)m)\le 2^m(m/d)^{(1-c)m}$. A union bound over the fewer than $N^2$ pairs of draws shows that some pair of draws has overlap at least $(1-c)m$ with probability at most $N^2\,2^m(m/d)^{(1-c)m}$, which is at most $\delta$ by assumption. On the complementary event the $N$ draws are distinct and all pairwise overlaps are below $(1-c)m$, so \cref{lem:overlap} applies with this $c$ and $B=1$, since $0\le\pair{y}{u}\le1$ for all $u\in\c V$ gives $\pair{y}{x}\pair{y}{x-v}\le1$. This yields $L_{\c Y,\c V,I}\le 1/(cm)$, $\Sigma=\frac{T}{2cm}I$, and $R_T\le2\sqrt{T\log(2N)/c}$. 
\end{proof}

\subsection{Discussion for \cref{subsection:random-embedding-bounded-response}}
\label{apdx:random-embedding-discussion}
The condition of \cref{cor:random-action-sets} holds whenever $N\le\sqrt\delta\,\abs{\mathrm{MSet}(d,m)}^{(1-c)/2-O(1/\log(d/m))}$. Informally, letting $c\to0$ and $d/m\to\infty$: with high probability, a random subset of $\mathrm{MSet}(d,m)$ with up to $\abs{\mathrm{MSet}(d,m)}^{1/2-o(1)}$ actions is as easy for FTPL as an experts problem on its $N$ actions, at the price of the constant $2/\sqrt c$.

The rate $O(\sqrt{T\log N})$ is that of exponential weights run over the $N$ individual actions. Unlike \cref{thm:random-embedding}, for \cref{cor:random-action-sets}  no reparametrisation is needed, so FTPL keeps the original best-response oracle if a particular action set admits one. This suggests that determining when action sets that admit an efficient best response oracle have similar properties to random action sets is an interesting question for future work.

Improving the regret bound by reparametrisation as in  \cref{thm:random-embedding} makes the best response problems that FTPL solves at each step more complicated, because the constraints typically used to define the action set will no longer have nice representations. Thus, we likely destroy any special computational advantages from using FTPL on the original form of the problem. We interpret this as a proof of concept that reparametrisation can improve FTPL performance, and leave for future work whether such representations can be constructed in a way where computation remains efficient.

\end{document}